\documentclass[10pt,twocolumn,letterpaper]{article}
\usepackage[pagenumbers]{cvpr}
\usepackage{microtype,amsmath,amssymb,booktabs,graphicx,xcolor,placeins,longtable,multicol}
\usepackage[numbers,sort&compress]{natbib}
\definecolor{cvprblue}{rgb}{0.21,0.49,0.74}
\usepackage[pagebackref,breaklinks,colorlinks,allcolors=cvprblue]{hyperref}
\def\confName{CVPR}
\def\confYear{2027}
\newcommand{\rms}{\operatorname{RMS}}

\renewcommand{\topfraction}{0.92}
\renewcommand{\floatpagefraction}{0.86}
\title{When Gates Block Context:\\Faint Visual Inputs in Multimodal Models}
\author{Boyuan Sun\textsuperscript{1,3}\quad Xin Liu\textsuperscript{2}\quad Bo-Wen Yin\textsuperscript{1}\quad Modi Jin\textsuperscript{1}\\
Derek Li\textsuperscript{3}\quad Bryan Dai\textsuperscript{3}\quad Chi Liu\textsuperscript{3}\\[4pt]
\textsuperscript{1}VCIP, Nankai University\\
\textsuperscript{2}Washington University\quad
\textsuperscript{3}IQuest Research\\[3pt]
{\tt\small boyuansun@mail.nankai.edu.cn}}
\makeatletter
\renewcommand*\l@section[2]{\ifnum\c@tocdepth>0\relax\addvspace{4.5pt}\begingroup
 \parindent\z@\rightskip\@pnumwidth\parfillskip-\@pnumwidth\@tempdima2.4em
 \leavevmode\bfseries\advance\leftskip\@tempdima\hskip-\leftskip
 #1\nobreak\hfil\nobreak\hb@xt@\@pnumwidth{\hss#2}\par\endgroup\fi}
\renewcommand*\l@subsection{\@dottedtocline{2}{2.4em}{3.1em}}
\renewcommand*\l@subsubsection{\@dottedtocline{3}{4.2em}{3.4em}}
\newcommand{\supplementfrontpage}{%
 \twocolumn[{%
  \vspace*{.05in}
  {\raggedright\LARGE\bf Supplementary Material for When Gates Block Context:\\Faint Visual Inputs in Multimodal Models\par}
  \vspace{12pt}
  \noindent These supplementary materials extend the released-model comparison and its protocol, report the complete gate-mechanism factorials and residual trajectories, document the gradient-route and multimodal-interface supplements, the natural interface census and the same-position controls, and close with the mechanism figure supplement and the complete numerical record tables. Figure, table and equation numbers prefixed with ``S'' refer to this document; unprefixed numbers refer to the main paper, and the reference list in the main paper includes the works cited in these materials.\par
  \vspace{14pt}
  {\raggedright\Large\bf Contents\par}
  \vspace{2pt}
  \begingroup
  \color{black}
  \hypersetup{linkbordercolor=black,linkcolor=black,pdfborder={0 0 0}}
  \def\numberline##1\hskip-1em.~{\hb@xt@\@tempdima{##1\hfil}}%
  \fontsize{10}{15.2}\selectfont
  \@starttoc{toc}
  \endgroup
 }]%
 \clearpage
}
\makeatother
\begin{document}
\maketitle
% Exclude the main text from the supplementary contents list.
\addtocontents{toc}{\protect\setcounter{tocdepth}{-1}}
% Slightly compact leading and float spacing keep the signed main text on eight pages.
\linespread{0.985}\selectfont
\setlength{\textfloatsep}{16pt plus 2pt minus 4pt}
\setlength{\dbltextfloatsep}{16pt plus 2pt minus 4pt}
\begin{abstract}
Adding visual supervision reshapes the gradients of a gated language model, and we ask where. Shrinking one visual input toward zero raises its answer-loss gradient by up to twenty-three orders of magnitude, yet thirteen released multimodal checkpoints respond very differently. Some recover residual scale in the first block, while others stay near the normalization floor until a later context-mixing block. The value of the current-token gate organizes this split. A SiLU or linear gate closes as the input shrinks, blocks the historical context and amplifies the gradient, whereas a sigmoid gate stays half open and recovers at once, a pattern that holds across all four readout operators we test. Restoring the forward gate value removes up to twenty orders of magnitude of the amplification, against at most five for cutting its derivative. Because a visual feature enters the shared decoder at an image-dependent position, the same collapse also decides how the gradient returns to the visual connector and to the language decoder that reads it.
\end{abstract}

\begin{figure}[t]
\centering\includegraphics[width=\linewidth]{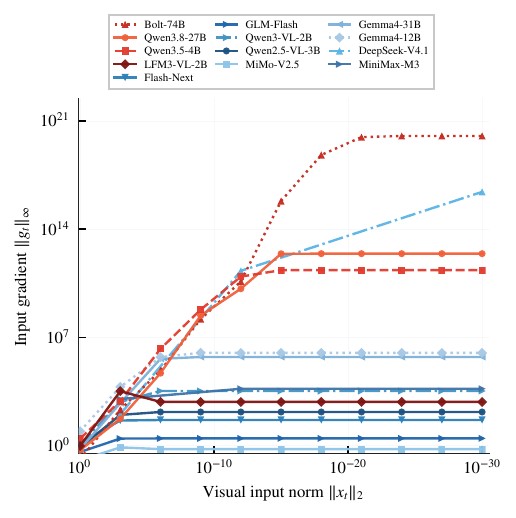}
\caption{\textbf{Faint visual inputs amplify gradients across released checkpoints.} Median input VJP $L_\infty$ over four examples versus input norm for all thirteen checkpoints. DeepSeek and MiniMax have the three positive radii of the CORE40 grid (Section~\ref{sec:phenomenon}).}\label{fig:hero}
\end{figure}

\section{Introduction}
Multimodal models still make weaker use of visual evidence than of text~\cite{eyeswideshut,vlmvisualloss,wu2025languageoverrules,yao2026trainingrecipes}, so how visual supervision reaches the parameters matters. Adding visual supervision to a language model changes its gradients, and not every visual input changes them gently. A visual token is not a vocabulary row. It is produced by an encoder and connector~\cite{llava,blip2,flamingo,internvl} or a native patch embedding~\cite{fuyu,eve,gemma4}, and it enters a decoder whose gates~\cite{gateddeltanet,mamba2,gatedattention}, normalization~\cite{rmsnorm,layernorm} and context mixers~\cite{transformer,mamba} set both the forward readout and the backward propagation. When one such input is driven small, its answer-loss gradient can grow by many orders of magnitude, yet only some released checkpoints also stall in the forward pass, with the residual held near the normalization floor until a later context-mixing block brings it back to its normal working scale.

We ask three questions. Which released multimodal checkpoints turn a faint visual input into an anomalous answer gradient? Which step of the computation decides this? And which part of the effect belongs to the multimodal interface that connects the image to the decoder?

Thirteen checkpoints share one scale protocol, and eleven add dense scans. Among the eleven checkpoints with residual trajectories the split is clean. All four whose readout gate closes at zero (SiLU~\cite{silu,swish} or linear) stall for two to seven blocks, and none of the seven sigmoid-gated~\cite{gatedattention} or attention checkpoints stalls, although some amplify by up to ten orders of magnitude. Flash-Next and Qwen3.8-27B show this within one family, since both place their first attention at block~3 and only the SiLU-gated model stalls. Restoring the forward gate value removes up to twenty orders of magnitude, whereas cutting its local derivative removes at most five and leaves most of the amplification in place.

Small or degenerate inputs are a known hazard in text models, from rarely updated embeddings~\cite{repdegeneration,glitchtokens,nearzero} to tied output rows~\cite{tiedembeddings}. The multimodal interface poses the question in a more general form. A visual input is computed from the image at every step by an encoder and connector, it can take any scale the connector produces, and it is read by decoders built from many different sequence mixers and readout gates. Released vision--language checkpoints therefore let us ask which readout operators turn a faint input into a stalled forward pass, and the shared connector gives the resulting gradient a route into the parameters of the whole image pathway. We study both questions with controlled input scales and same-example gate interventions in the spirit of causal mediation and activation patching~\cite{causalmediation,activationpatching}.

Our contributions are threefold. First, we measure the faint-input response of thirteen released multimodal checkpoints on one protocol and show that delayed residual recovery separates the families whose readout gate closes from those whose gate stays open. Second, a forward/backward gate factorial in six checkpoints and four operator types localizes the controlling variable in the forward gate value, and any healthy gate magnitude restores the readout. This also gives a practical test, since one forward pass at the visual positions separates a model that is merely sensitive to a faint input from one whose readout has stopped passing context. Third, we show that what makes the amplification consequential for multimodal models is its route. Following the amplified cotangent into a trainable connector, we find that one faint position redirects the projector update and, through the shared clipping budget, rescales the decoder update, so that a single weak image token shapes the whole multimodal update of that same training step.

\paragraph{Related work.} Imbalanced multimodal gradients~\cite{multimodalhard,ogmge,balgrad} and text-capability loss after visual adaptation~\cite{mllmforgetting,sink,yao2026trainingrecipes,wu2025languageoverrules,crossmemorization,continualvl,linguisticknowledge,formatcalibration} are usually attributed to training recipes~\cite{liu2026rosetta}, update conflicts~\cite{pcgrad,disentangledgradient,modalitydecoupled} or projector drift~\cite{progressivealignment,portal,unseenbias}; clipping-aware optimizers~\cite{aggc,clipping} and representation-gap analyses~\cite{mindgap,seewhatimean} approach the same symptoms from the optimizer and embedding side. Hybrid gated decoders~\cite{gateddeltanet,deltanet,mamba,jamba,nemotronh,hyperconnections} now host released vision--language and omni-modal checkpoints~\cite{qwen38,qwen35,nemotron35bolt,lfm3vl,mimov25,humanomni,humanomniv2} used for streaming video~\cite{deltastreamer}, geolocation~\cite{geoagent} and visual reasoning~\cite{dvpr}, which makes the readout operator at the interface the natural unit of analysis. All four closing-gate checkpoints in our panel were released in 2026, so the question concerns the decoders that new multimodal models and agentic systems~\cite{agentsa1,mlevolve,sail} are being built on.

Sequence-model analyses relate gated recurrences to implicit attention~\cite{mambahiddenattention,ssmattentionunify,lineartransformer} and compare mixing operators~\cite{retnet,rwkv,gla,gsa}, and stability work traces large gradients to normalization placement~\cite{preln,deepnet}, residual scaling~\cite{fixup,rezero}, precision~\cite{instabilities,stablelowprecision,bf16} and depth~\cite{vanishing,shatteredgradients,glorot}. Interpretability work localizes computations by patching activations or paths~\cite{causalmediation,rome,activationpatching}, and analyses of massive activations and attention sinks~\cite{massiveactivations,attentionsink} show that a few positions of atypical scale can dominate a residual stream; our scale intervention is the complementary small-amplitude case, applied to a continuous visual position of a gated multimodal decoder with a shared connector.

\begin{table*}[t!]\centering\small
\setlength{\tabcolsep}{4pt}
\begin{tabular*}{\linewidth}{@{\extracolsep{\fill}}lccccccc@{}}\toprule
Checkpoint & Sequence mixer & Readout gate & Natural min $q$ & Min.\ gain & Max.\ gain & Recovery & FP32 overflow\\\midrule
Bolt-74B~\cite{nemotron35bolt} & Mamba2 hybrid & SiLU & $28.6$ & $7.25\!\times\!10^{22}$ & $4.45\!\times\!10^{23}$ & 7 & yes\\
DeepSeek-V4.1~\cite{deepseekv41} & Attention & none & -- & $2.55\!\times\!10^{17}$ & $6.09\!\times\!10^{17}$ & -- & no\\
Qwen3.8-27B~\cite{qwen38} & GDN hybrid & SiLU & $193.9$ & $7.34\!\times\!10^{13}$ & $7.12\!\times\!10^{14}$ & 3 & no\\
Qwen3.5-4B~\cite{qwen35} & GDN hybrid & SiLU & $22.3$ & $8.32\!\times\!10^{11}$ & $5.13\!\times\!10^{12}$ & 3 & no\\
Gemma4-31B~\cite{gemma4} & Attention & none & $1127$ & $7.94\!\times\!10^{6}$ & $1.01\!\times\!10^{10}$ & 0 & no\\
MiniMax-M3~\cite{minimaxm3} & Attention & none & -- & $1.25\!\times\!10^{6}$ & $5.38\!\times\!10^{7}$ & -- & no\\
Gemma4-12B~\cite{gemma4} & Attention (patch) & none & $1935$ & $1.84\!\times\!10^{6}$ & $2.24\!\times\!10^{8}$ & 0 & no\\
Qwen2.5-VL-3B~\cite{qwen25vl} & Attention & none & $236.5$ & $1.92\!\times\!10^{4}$ & $3.47\!\times\!10^{5}$ & 0 & no\\
Qwen3-VL-2B~\cite{qwen3vl} & Attention & none & $178.8$ & $2.08\!\times\!10^{4}$ & $1.63\!\times\!10^{5}$ & 0 & no\\
LFM3-VL-2B~\cite{lfm3vl} & Short conv.\ hybrid & linear & $3.7$ & $2.97\!\times\!10^{2}$ & $2.93\!\times\!10^{3}$ & 2 & no\\
Flash-Next~\cite{qwen38flashnext} & GDN hybrid & sigmoid & $9.0$ & $9.72\!\times\!10^{1}$ & $4.27\!\times\!10^{2}$ & 0 & no\\
GLM-Flash~\cite{glm5} & Linear-attn.\ hybrid & sigmoid & $1.4$ & $9.34\!\times\!10^{0}$ & $2.17\!\times\!10^{1}$ & 0 & no\\
MiMo-V2.5~\cite{mimov25} & Attention & none & $5.1$ & $3.54\!\times\!10^{0}$ & $1.70\!\times\!10^{1}$ & 0 & no\\
\bottomrule\end{tabular*}
\caption{\textbf{Cross-model response, operator and natural amplitude.} Rows are ordered by maximum amplification, and the readout gate is the current-token multiplier on the mixer output. Gains compare $r=10^{-30}$ with native amplitude over four examples, recovery is the first zero-based block whose residual RMS reaches $\sqrt\epsilon$, and natural min $q=\rms/\sqrt\epsilon$ is the smallest value over 128 natural images; recovery and $q$ are measured for the eleven complete checkpoints. Zero-closing SiLU or linear gates coincide with delayed recovery in every case, and the natural margins above $q=1$ span three orders of magnitude.}\label{tab:crossmodel_summary}
\end{table*}

\section{Faint inputs, amplified gradients}\label{sec:phenomenon}
Table~\ref{tab:crossmodel_summary} and Figure~\ref{fig:hero} summarize thirteen checkpoints on the common CORE40 grid, which crosses the four fixed probes and two same-position directions with five conditions (native amplitude, $10^{-3}$, $10^{-12}$, $10^{-30}$ and zero) for 40 records per checkpoint. Eleven checkpoints are complete, with dense thirteen-radius scans, residual trajectories and the 128-image natural panel. DeepSeek-V4.1-Flash~\cite{deepseekv41,deepseekv4} and MiniMax-M3~\cite{minimaxm3,minimax01} contribute the CORE40 grid. Beyond the gradient itself, the residual scale along depth separates a sensitive model from one whose forward pass has stalled.

\begin{figure}[t]
\centering\includegraphics[width=\linewidth]{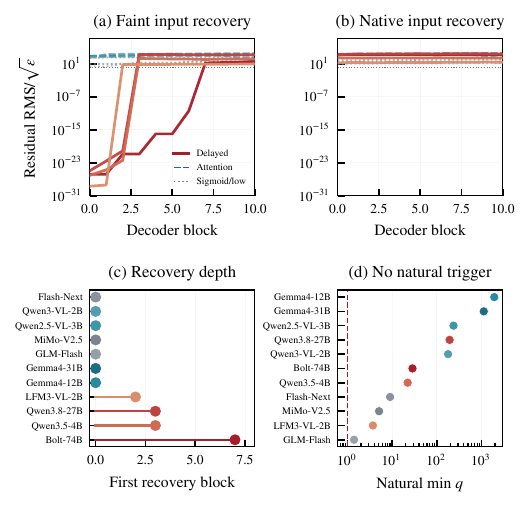}
\caption{\textbf{Delayed residual recovery separates the gated families.} Residual RMS by decoder block at (a) faint and (b) native input, (c) first block reaching the entry-$\epsilon$ reference and (d) smallest natural visual $q$ over 128 images, for every depth-measured checkpoint.}\label{fig:recovery}
\end{figure}

\subsection{Delayed recovery in gated families}
Amplification itself is widespread, but its size and its forward signature split the checkpoints into two groups (Figure~\ref{fig:natural}). In Qwen3.8-27B~\cite{qwen38}, Qwen3.5-4B~\cite{qwen35} and Bolt~\cite{nemotron35bolt}, the gradient at the faint input exceeds its native value by about twelve to twenty-three orders of magnitude, and the residual stays at the normalization floor for several blocks before it recovers (Figure~\ref{fig:recovery}). In absolute terms the Qwen3.8-27B gradient reaches $10^{11}$ to $10^{13}$, far beyond the FP16 maximum of $6.5\times10^{4}$. The recovery block is identical across the four examples of each model and coincides with its first attention block, block~3 for both Qwen models and block~7 for Bolt, whose earlier blocks are four Mamba~\cite{mamba2} and three MoE~\cite{moe} layers. LFM~\cite{lfm3vl,lfm2} follows the same pattern on a smaller scale and recovers at its first attention block~2 with a gain of only $10^{2}$ to $10^{3}$. The common factor is the operator in front of the first context readout. Each of these models multiplies its history by a current-token factor that vanishes with the input, so context held by earlier positions cannot reach the residual until an attention block reads it directly.

The remaining checkpoints separate amplification from delay. Both Gemma4 models~\cite{gemma4} amplify the faint-input gradient by up to ten orders of magnitude yet recover in block~0, and DeepSeek and MiniMax reach $6\times10^{17}$ and $5\times10^{7}$ without any closing gate, so a large gradient alone does not reveal a closed readout. The two Qwen attention models~\cite{qwen3vl,qwen25vl} and MiMo~\cite{mimov25} amplify less and also recover at once. Flash-Next~\cite{qwen38flashnext} and GLM-Flash~\cite{glm5} give the sharpest contrast, with a multiplicative but sigmoid readout gate, immediate recovery and gains below $10^{3}$. What matters is therefore whether the readout gate can close at all.

\subsection{What sets the size of the gain}
Two factors shape the amplification. The first acts at the entry. A faint vector entering an RMS normalization with $q\ll1$ is dominated by $\epsilon$, so the normalized output shrinks linearly with the input while the local derivative saturates near $1/\sqrt\epsilon$. Every checkpoint pays this entry factor, and together with a steep downstream cotangent it can be large on its own, as DeepSeek shows with $10^{17}$ and no closing gate. The second factor appears only when the readout gate closes. Each block that multiplies the history by a vanishing current-token gate passes on another floor-level signal, and the next normalization again sees an $\epsilon$-dominated input. Among the gated families the gain grows with the length of this stall. LFM stalls for two blocks behind a linear gate and gains $10^{3}$, the Qwen GDN models stall for three blocks and gain $10^{12}$ to $10^{15}$, and Bolt stalls for seven blocks and reaches $10^{23}$, the largest value in the panel. The size of each step follows from the floor constant. A normalization whose input lies below its epsilon passes a perturbation through with gain about $c/\sqrt\epsilon$, which is $10^{3}$ at $\epsilon=10^{-6}$, so the entry and $K$ stalled blocks predict roughly $(K+1)\log_{10}(1/\sqrt\epsilon)$ orders of magnitude. This gives 12 for the Qwen GDN models, against observed medians of 12.4 and 14.4, and 20 for Bolt with $\epsilon=10^{-5}$, against 23.2. The same constant shapes the curves in Figure~\ref{fig:natural}, which climb while successive blocks fall below their floors and level off once all stalled blocks are in that regime, near $10^{-12}$ to $10^{-15}$ for the Qwen models and $10^{-21}$ for Bolt. LFM, whose short-convolution multiplier has no gate normalization, already saturates near $10^{-3}$ at a gain of $10^{3}$. The stall thus adds a depth-dependent component, which the readout gate controls.

\subsection{How far natural inputs sit from the floor}
Over 128 natural images, the smallest visual $q$ ranges from 1.4 in GLM-Flash and 3.7 in LFM to more than 1000 in both Gemma models, a spread of three orders of magnitude that is set by the interface rather than by the gate type. LFM combines a closing gate with the second smallest margin, whereas the Qwen GDN models keep margins of 22 to 194. The margin column therefore ranks the interfaces by how soon training would bring them into the faint regime.

Installing an ordinary prompt embedding at the same slot and radius reproduces the visual-direction response at the smallest radius. The amplification is thus tied to the amplitude at that position and to the readout that follows. Section~\ref{sec:mechanism} confirms this directly by intervening on the gate inside six released checkpoints.

\section{Measurement protocol}\label{sec:protocol}
\begin{table}[t]\centering\small
\setlength{\tabcolsep}{3pt}
\begin{tabular*}{\linewidth}{@{\extracolsep{\fill}}lccc@{}}\toprule
Measurement & Models & Cases & Records\\\midrule
CORE40 grid & 13 & $4\times2\times5$ & 520\\
Dense scale grid & 11 & $4\times2\times13$ & 1144\\
Gate factorial & 6 & $4\times4$ & 96\\
Natural interface panel & 11 & 128 images & --\\
\bottomrule\end{tabular*}
\caption{Experimental coverage. The dense grid contains the CORE40 conditions, and every checkpoint uses the same four domain probes with a visual and a same-slot lexical direction.}\label{tab:coverage}
\end{table}
\subsection{Released interfaces and fixed examples}
Table~\ref{tab:coverage} summarizes the measured grids. The eleven complete checkpoints see the same 128 images, 32 each from VQAv2~\cite{vqav2}, TextVQA~\cite{textvqa}, ChartQA~\cite{chartqa} and COCO captions~\cite{cococaptions}, chosen deterministically after image-byte deduplication together with their questions and answers. The first image of each domain supplies the four probes, on which DeepSeek and MiniMax are measured. Each model keeps its native processor, template and visual pathway, an encoder--connector frontend~\cite{llava15,qwen2vl,siglip} or, in Gemma4-12B, an encoder-free patch embedding~\cite{gemma4,fuyu}. Sequences hold at most 256 visual positions and 512 tokens, no token compression~\cite{fastv,llavascissor} is applied, and answer spans are explicit. Weights are frozen and computation follows FP32 reference paths~\cite{pytorch,transformerslib} (Appendices~\ref{app:expanded_protocol} and~\ref{app:rmm_protocol}), with the FP8 constants of MiMo~\cite{fp8} dequantized directly to FP32 instead of being rounded through BF16 first.

\subsection{A single post-interface input leaf}
\begin{figure*}[t!]
\centering\includegraphics[width=\textwidth]{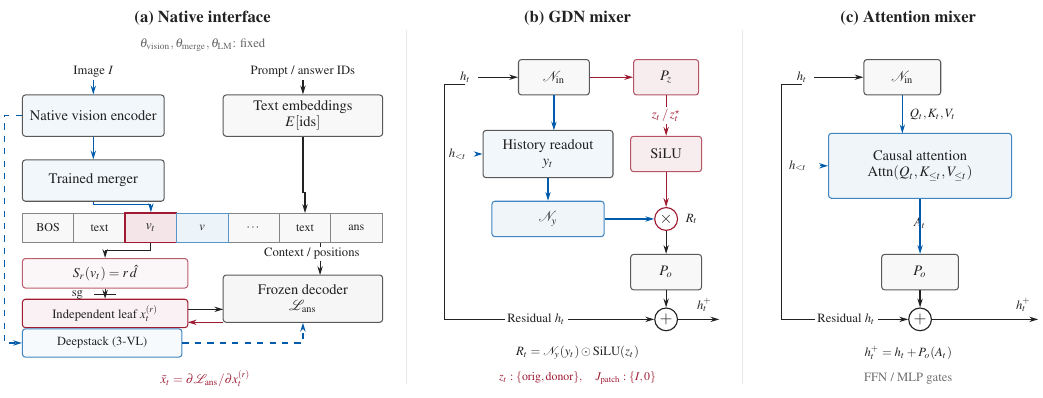}
\caption{\textbf{The experiment changes one released-interface input and separates gate forward values from backward paths.} Visual pathway and language-model weights stay frozen, and the input leaf is formed after the numerical replacement. The diagram shows the Qwen encoder/connector pathway, in which normalization precedes multiplication by $\operatorname{SiLU}(z)$. The intervention crosses original or restored preactivation with a kept or cut patch Jacobian.}\label{fig:structure}
\end{figure*}

Let $X=(x_0,\ldots,x_{T-1})$ be the merged decoder input and $t>0$ the first visual position (Figure~\ref{fig:structure}). All other positions and the native positional and visual side inputs stay unchanged, and for a requested radius $r>0$ we set
\begin{equation}
 x_t(r)=r\,\frac{x_t^{\rm native}}{\|x_t^{\rm native}\|_2}.
 \label{eq:scaleinput}
\end{equation}
The replacement is applied before an independent input leaf is created, so the measured derivative excludes the Jacobian of the rescaling itself. For answer positions $\mathcal A$ we measure
\begin{equation}
 \mathcal L=-\frac1{|\mathcal A|}\sum_{i\in\mathcal A}\log p(a_i\mid X_{<i}),
 \quad g_t=\frac{\partial\mathcal L}{\partial x_t},
 \label{eq:answerloss}
\end{equation}
where $X_{<i}$ denotes the causal positions before target $a_i$. The primary response is $\|g_t\|_\infty$, accompanied by the FP64 $L_2$ norm and the actual FP32 norm reduction. The dense scan covers native amplitude, $1,10^{-3},\ldots,10^{-30}$ and zero, and the lexical control installs an ordinary prompt embedding at the same slot with matched radius. Appendices~\ref{app:rmm_scan} and~\ref{app:rmm_depth} list every record of both directions.

\subsection{Amplitude versus propagation}
To compare an input with the first normalization floor of its model, we use the dimensionless ratio
\begin{equation}
 q(x)=\frac{\rms(x)}{\sqrt\epsilon}
     =\frac{\|x\|_2}{\sqrt{d\epsilon}},
 \label{eq:qscale}
\end{equation}
where $d$ is the input width and $\epsilon$ the entry-normalization epsilon~\cite{rmsnorm}. A value $q\gg1$ means that normalization sees an ordinary vector, while for $q\lesssim1$ the epsilon dominates and the normalized output shrinks with the input. Layer hooks record the residual scale and readout at the selected position along depth, with native side injections such as Qwen3-VL deepstack~\cite{deepstack} left active.

\begin{figure}[t]
\centering\includegraphics[width=\linewidth]{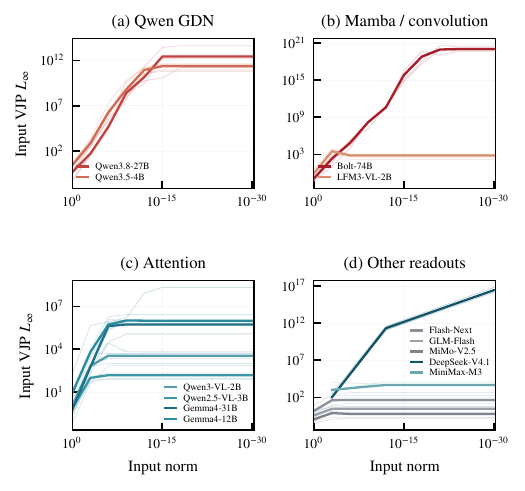}
\caption{\textbf{Dense scans by architecture family.} Input VJP $L_\infty$ versus input norm, with thin lines for the four cases and thick lines for their median, for (a) Qwen GDN, (b) Mamba/convolution, (c) attention and (d) other readouts.}\label{fig:natural}
\end{figure}

\section{Current gates block context}\label{sec:mechanism}
\begin{figure*}[t]
\centering
\includegraphics[width=\textwidth]{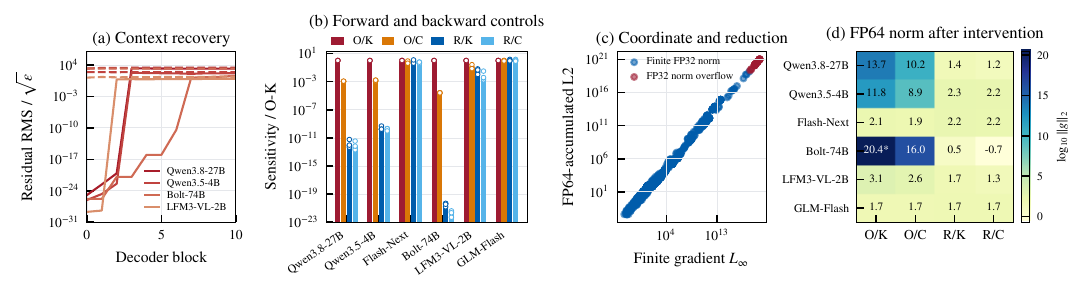}
\caption{\textbf{Forward readout controls the response, and finite coordinates coexist with FP32 overflow.} (a) Four-case median residual trajectories with native input dashed and faint input solid. (b) Median sensitivity of each arm relative to O/K in all six factorial checkpoints, forward restoration in blue and derivative cutting in amber. (c) Maximum finite coordinate versus FP64 norm for all 1144 dense-scan records, red marking FP32-overflowing reductions. (d) Median $\log_{10}$ FP64 norm per checkpoint and arm, a star marking FP32 overflow.}\label{fig:mechanisms}\label{fig:forwardfactorial}
\end{figure*}
\subsection{The gate and its two local paths}
Table~\ref{tab:crossmodel_summary} lists the native readout gates. In the Qwen GDN readout~\cite{gateddeltanet,deltanet}, each per-head normalization domain~\cite{rmsnorm} combines the historical readout $y$, the gate preactivation $z$ and a learned diagonal gain $\Gamma$ as
\begin{equation}
 N(y)=\frac{\Gamma y}{\sqrt{\|y\|_2^2/m+\epsilon}},
 \qquad R=N(y)\odot\operatorname{SiLU}(z).
 \label{eq:actualreadout}
\end{equation}
Here $m$ is the size of one per-head normalization domain. Writing $D_v=\operatorname{diag}(v)$ and $a=\operatorname{SiLU}(z)$, the two local Jacobians of the readout with respect to $y$ and $z$ are
\begin{equation}
 J_y=D_a J_N(y),\qquad
 J_z=D_{N(y)}D_{\operatorname{SiLU}'(z)}.
 \label{eq:gatepaths}
\end{equation}
At $z=0$ the forward output and $J_y$ vanish, while $J_z=D_{N(y)}/2$ stays nonzero. The gate thus switches off the history path in the forward pass but leaves a backward path open through $z$, so the gradient still reaches the faint token.

If the current-token branch scales as $z(r)=O(r)$ while the history and projections stay bounded, then $\operatorname{SiLU}(z)=z/2+O(z^2)$~\cite{silu} gives $R=O(r)$ even when the history is large. The hidden constant matters, because the next normalization divides this small readout by $\sqrt\epsilon$ rather than by its own scale, and each stalled block therefore contributes the factor of about $10^{3}$ counted in Section~\ref{sec:phenomenon}. A linear multiplier $C(r)=O(r)$ suppresses a short-convolution history~\cite{gatedconv,hyena} in the same way in LFM, and Bolt's Mamba2 order~\cite{mamba2,nemotronh}, which normalizes after the product, gives $N(u)=O(r)$ once the product falls below the epsilon floor. A sigmoid gate~\cite{lstm,gatedattention} behaves differently, since $\operatorname{sigmoid}(z)=1/2+O(z)$ passes half of the normalized history at $z=0$. Successive small readouts therefore keep the residual near the floor until a context path such as attention supplies a normal-scale signal.

For a readout cotangent $h_R=\partial\mathcal L/\partial R$, the two paths enter the block-input gradient as
\begin{equation}
 g_{x,\mathrm{readout}}=
 J_{y,x}^{\mathsf T}J_y^{\mathsf T}h_R+
 J_{z,x}^{\mathsf T}J_z^{\mathsf T}h_R,
 \label{eq:localchain}
\end{equation}
with $J_{y,x}=\partial y/\partial x$ and $J_{z,x}=\partial z/\partial x$. Cutting the second term tests only the backward path. Changing the forward readout changes the later states, the cotangent $h_R$ and every Jacobian evaluated along the way, so it tests whether the stalled forward trajectory is the cause.

\begin{table}[t]\centering\small
\setlength{\tabcolsep}{3pt}
\begin{tabular*}{\linewidth}{@{\extracolsep{\fill}}lcccc@{}}\toprule
Arm & Forward gate & Patch Jacobian & Donor & Changes\\\midrule
O/K & Original & Identity & -- & None\\
O/C & Original & Zero & -- & Backward\\
R/K & Restored & Identity & Same case & Forward\\
R/C & Restored & Zero & Same case & Both\\
\bottomrule\end{tabular*}
\caption{Forward/backward factorial. Restored values come from the same example at native amplitude.}\label{tab:factorial_design}
\end{table}
\subsection{A forward/backward factorial}
The factorial separates the two paths of Eq.~\eqref{eq:localchain} by crossing the forward value that later blocks see with the Jacobian the backward pass uses at the first gate. At radius $10^{-30}$ we patch the first gate preactivation with a donor $z_c$ taken from the same example and checkpoint at native amplitude (Table~\ref{tab:factorial_design}). With stop-gradient $\operatorname{sg}$~\cite{ste,simsiam}, the four arms replace the gate preactivation $z$ by
\begin{equation}
 \begin{array}{ll}
 \mathrm{O/K}:z,&\mathrm{O/C}:\operatorname{sg}(z),\\
 \mathrm{R/K}:z+\operatorname{sg}(z_c-z),&
 \mathrm{R/C}:\operatorname{sg}(z_c).
 \end{array}
 \label{eq:factorial}
\end{equation}
O/R selects the original or restored forward value and K/C keeps or cuts the patch Jacobian. A custom autograd patch~\cite{pytorch} returns the donor exactly, as in activation patching~\cite{activationpatching}, and downstream derivatives follow the changed forward state (Appendices~\ref{app:expanded_gate} and~\ref{app:rmm_gate}).

Restoring the forward preactivation while keeping the patch derivative lowers the input gradient by $1.7\times10^{11}$ to $2.1\times10^{12}$ in the 27B model and by $2.0\times10^{9}$ to $6.0\times10^{9}$ in the 4B model, which leaves it about three orders above its native value, the size of the entry factor alone. Cutting only the derivative lowers it by about $10^{3}$ and leaves responses of $10^{8}$ to $10^{10}$. The forward trajectory explains the gap. Restoration moves recovery from block~3 to block~0 in all eight examples, so context reaches the residual immediately and every later cotangent changes with it. The cut arm removes only the derivative path through the first gate, which accounts for about three of the twelve orders that restoration removes. The remainder travels through the later stalled blocks, whose floor-level normalizations the cut leaves in place and whose stall only a restored forward value can end.

\subsection{Other readout operators}
Bolt normalizes after $y\odot\operatorname{SiLU}(z)$, the reverse of Eq.~\eqref{eq:actualreadout}. Restoring its first Mamba2 preactivation brings the gradient from about $10^{20}$ to below one, while cutting the derivative leaves about $10^{15}$. In LFM, $R=C\odot\operatorname{Conv}(B\odot x)$, and restoring $C$ lowers its milder gradients from $10^{3}$ to about 10. In the sigmoid-gated Flash and GLM~\cite{qwen38flashnext,glm5,gatedattention}, whose gate sits at $0.5$ at the faint input, restoration changes sensitivity by at most a factor of about two, since a gate that cannot close has nothing left to reopen.

Across the three closing operators the size of the rescue tracks the length of the stall it removes. Restoration removes about twenty orders of magnitude in Bolt, which stalls for seven blocks, nine to twelve in the Qwen models, which stall for three, and one to two in LFM, which stalls for two behind a linear gate. This matches the ordering of the faint-input gain, so the gate accounts for its depth-dependent part.

\subsection{Trajectory before gradient}
Figure~\ref{fig:mechanisms}(a,b) pairs the forward trajectories with the backward response. The trajectories and the sensitivities split along the forward value, with both original-value arms stalled and both restored-value arms recovered, whereas a dominant derivative would have let O/C remove the amplification without moving the forward residual trajectory.

\begin{figure*}[t]
\centering\includegraphics[width=\textwidth]{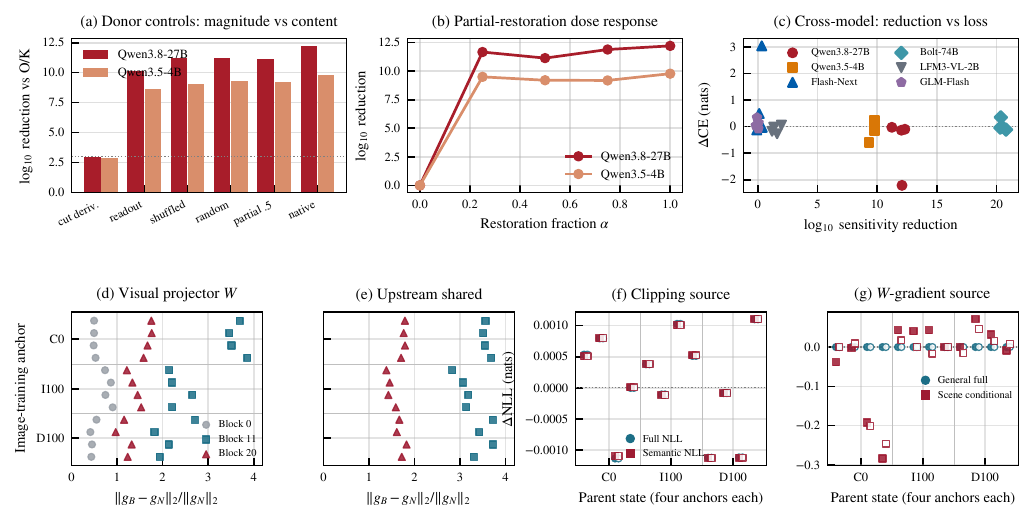}
\caption{\textbf{What restoring the forward gate does, and how the cotangent reaches parameters.} (a) Median log$_{10}$ gradient reduction relative to O/K for each donor arm in the two Qwen GDN models. (b) Partial-restoration dose response. (c) Signed answer-loss change versus log$_{10}$ sensitivity reduction in the R/K arm of six checkpoints. (d--g) Nemotron-H-8B adapter cohort. (d,e) Relative gradient change $\|g_B-g_N\|_2/\|g_N\|_2$ at blocks 0, 11 and 20 for the projector $W$ and the upstream shared parameters. (f,g) NLL change of one update when the clipping or the $W$-gradient source is swapped, filled and open markers fixing the other source to native and B-only.}\label{fig:repairoutcomes}
\end{figure*}
\subsection{Numerics and answer loss}
All 1144 dense-scan gradient coordinates are finite. Bolt nevertheless records 40 FP32 norm reductions that overflow (Figure~\ref{fig:forwardfactorial}(c,d)), 36 after removing duplicate zero inputs, while the other ten complete models have none. Reduction precision~\cite{mixedprecision} is therefore the first numerical failure point.

\section{The multimodal interface}\label{sec:interface}
A visual input is the continuous output of an encoder~\cite{clip,siglip} and connector~\cite{llava15,honeybee,llavaoctopus}, or of a native patch embedding~\cite{fuyu,eve}, delivered to a decoder shared with language. Its scale is set by the visual pathway, and whether the decoder reads it is set by the current-token gate. This section follows the gradient from the gate into the shared parameters and into the answer loss they are fit to.

\subsection{From a visual feature to a shared readout}
For a connector $x_t=Wv_t$, the interface cotangent enters the ordinary parameter chain through
\begin{equation}
 \nabla_W\mathcal L=\sum_{t\in\mathcal V}g_t v_t^{\mathsf T},
 \label{eq:visualaccumulation}
\end{equation}
where $\mathcal V$ is the set of visual positions and, for a multi-layer connector, $W$ is its last linear map and $v_t$ the activation that feeds it, while a full visual pathway $x_t=f_\phi(I)_t$ that includes the encoder parameters $\phi$ gives
\begin{equation}
 \nabla_\phi\mathcal L=\sum_{t\in\mathcal V}
 J_{f_\phi(I)_t,\phi}^{\mathsf T}g_t.
\end{equation}
With the gate closed, Eq.~\eqref{eq:localchain} routes the answer-loss sensitivity through $J_z$ while the $J_y$ path vanishes, and Eq.~\eqref{eq:visualaccumulation} accumulates that cotangent into the connector and, through the residual, into the decoder. A vocabulary lookup deposits its gradient into one row selected by the token ID~\cite{tiedembeddings,nearzero}, whereas a visual feature spreads it over the connector according to the actual features $v_t$. The sum in Eq.~\eqref{eq:visualaccumulation} also shows how one faint position affects the whole image, since its amplified outer product $g_tv_t^{\mathsf T}$ outweighs those of all normal-scale positions. Under global gradient clipping~\cite{clipping,clippingtheory} the whole update is then rescaled by that single term, so the faint position sets the direction of the connector update and shrinks the effective step of every other parameter group that shares the same clipping budget (Figures~\ref{fig:nig1} and~\ref{fig:paths}).

\subsection{Following the cotangent into parameters}
Panels (d--g) of Figure~\ref{fig:repairoutcomes} follow the cotangent into a trainable connector in a dedicated adapter cohort. A Nemotron-H-8B~\cite{nemotronh} decoder receives mature fixed visual features through a trainable FP32 projector $W$ and is adapted with decoder LoRA~\cite{lora} under Adam~\cite{adam,adamw}, while the base embeddings and Mamba weights stay frozen. Three related states are compared, the parent COMMON0 and its descendants after 100 image steps (I100) and 100 description steps (D100), each on four image-training anchors. In each case we compute the native parameter gradient $g_N$ and the gradient $g_B$ obtained when one block uses the B-only Jacobian of its readout normalization, an intervention that keeps every forward value. Global norm clipping with cap~1 acts once, after the backward pass and before the Adam step, on the concatenated projector and decoder LoRA gradient.

The cotangent reaches the projector first and most strongly. Changing the readout Jacobian at block~0 alters the projector gradient by about half of its norm, and at blocks 11 and 20 by 1.0 to 3.9 times its norm (Figure~\ref{fig:repairoutcomes}(d)), whereas the shared upstream parameters have no block-0 path and change by 1.4 to 3.7 times their norm at the later blocks (panel e). Both groups respond most strongly at block~11, so the readout Jacobian reshapes the update throughout the depth of the decoder. The clipping step then couples the two groups. Swapping only the clipping coefficient between native and B-only moves General NLL by at most $1.1\times10^{-3}$ nats (panel f), while swapping only the projector gradient leaves General NLL exactly unchanged and moves the scene-conditional loss by up to 0.28 nats, almost entirely in the parent state (panel g). The readout path therefore redirects the projector update itself and, through the shared clipping budget, rescales the decoder step of the same iteration. The least adapted parent state shows the largest shift. The same coupling arises in any setup where a projector and decoder share one clipping budget, as in standard visual instruction tuning of a projector together with the decoder~\cite{llava15}.

\begin{table}[t]\centering\small
\setlength{\tabcolsep}{3pt}
\begin{tabular*}{\linewidth}{@{\extracolsep{\fill}}lccccc@{}}\toprule
 & & \multicolumn{2}{c}{Cut (O/C)} & \multicolumn{2}{c}{Restore (R/K)}\\
\cmidrule(lr){3-4}\cmidrule(lr){5-6}
Checkpoint & Gate & Red. & $\Delta$CE & Red. & $\Delta$CE\\\midrule
Qwen3.8-27B & SiLU & 2.98 & 0 & 12.05 & $-0.120$\\
Qwen3.5-4B & SiLU & 2.84 & 0 & 9.76 & $-0.108$\\
Bolt-74B & SiLU & 4.60 & 0 & 20.39 & $-0.027$\\
LFM3-VL-2B & linear & 1.00 & 0 & 1.47 & $-0.100$\\
Flash-Next & sigmoid & 0.21 & 0 & 0.22 & $+0.230$\\
GLM-Flash & sigmoid & 0.00 & 0 & $-0.01$ & $+0.090$\\
\bottomrule\end{tabular*}
\caption{\textbf{Cutting the derivative versus restoring the forward gate.} Median over four probes of the $\log_{10}$ reduction of $\|g_t\|_\infty$ relative to O/K, and median answer-CE change in nats, at input norm $10^{-30}$. O/C leaves CE unchanged by construction.}\label{tab:repair_summary}
\end{table}
\subsection{Restoration and the answer loss}
If the forward gate value controls the response, restoring it should also change the answer loss, and Table~\ref{tab:repair_summary} and Figure~\ref{fig:repairoutcomes} confirm this in the delayed-recovery families. Qwen3.8-27B improves answer CE in all four examples, by 0.03 to 2.21 nats, and Qwen3.5-4B, Bolt and LFM improve in three of four, together with sensitivity reductions of up to twenty orders of magnitude. Reopening the readout therefore changes both the direction and the size of the update.

The sigmoid-gated models, whose readout never closed, improve in two (Flash) and one (GLM) of four examples, and Flash shows the largest loss increase, 3.04 nats. A donor control sharpens the picture (Table~\ref{tab:donor_controls}). Random or shuffled donors of matched norm remove about eleven orders of magnitude in Qwen3.8-27B and nine in Qwen3.5-4B, within one order of the native donor and far beyond the three of the cut arm, so a healthy magnitude is what the restored gate needs. The partial-restoration curve in Figure~\ref{fig:repairoutcomes}(b) agrees, since a quarter of the native gate value already recovers most of the reduction, so the readout behaves like a switch that opens as soon as the gate value leaves zero. 

\subsection{Implications for gated multimodal models}
First, a visual-position gradient that jumps by many orders of magnitude looks like an optimization instability~\cite{instabilities}, and the residual scale at that position tells whether the readout has stopped passing context. Second, the choice of readout gate decides how a hybrid decoder treats a weak visual feature (Section~\ref{sec:discussion}). Third, the donor control shows that a healthy magnitude at the gate is enough to leave the faint regime. Normalizing or rescaling the connector output~\cite{honeybee,unseenbias} therefore addresses the cause at the interface, whereas gradient clipping~\cite{clipping,aggc} only bounds its symptom. The natural margin in Table~\ref{tab:crossmodel_summary} shows which interfaces would benefit first.
\section{Discussion}\label{sec:discussion}
\paragraph{Where faint visual inputs could come from.} In text models a small input can arise from vocabulary rows that are rarely updated~\cite{repdegeneration,nearzero}, but the origin differs at the multimodal interface. The natural census measures how far each released interface sits from the floor, which makes the training dynamics that could close that margin the next question. Weight decay acting through normalized layers~\cite{weightdecaymechanisms,normmatters} and the norm mismatch between visual and text tokens in pre-norm decoders~\cite{unseenbias} are natural candidates, as are padding tiles, masked patches and dropped video frames, and all of them act on the connector output that Eq.~\eqref{eq:visualaccumulation} shows to be the first parameter group on the gradient route. Because one connector produces every image position, a recipe that shrinks a feature direction shrinks it for the whole image at once, which a single unused vocabulary row can never do. The recovery block measured here gives training runs that test these sources a direct, inexpensive readout that needs only one forward pass per probe.

\paragraph{Why a half-open gate protects the readout.} Sigmoid output gates were adopted in attention layers to remove attention sinks~\cite{gatedattention}, and our measurements give a second reason. Because a sigmoid gate passes half of the normalized history at zero preactivation, a faint current token never cuts the decoder off from its context, and the residual recovers in the first block of both sigmoid-gated checkpoints. The within-family contrast of Flash-Next and Qwen3.8-27B makes the gate a direct design lever. Both gates are one elementwise multiplication, so choosing the half-open one costs nothing in throughput or memory during either training or inference. Together with massive activations and attention sinks~\cite{massiveactivations,attentionsink} at the dominant end, this makes the scale of individual positions a design target for gated decoders at both ends of the activation range.

\section{Conclusion}
Shrinking one visual input shows that multimodal supervision acts on a gated decoder through its current-token readout. A SiLU or linear gate closes with the input, stalls the residual stream and amplifies the answer-loss gradient by up to twenty-three orders of magnitude, while a sigmoid gate stays half open and does neither. Restoring the forward gate value removes this amplification and improves the answer loss. As gated hybrids become a common multimodal backbone, the readout gate decides whether a weak visual feature is read, or blocked and amplified on its way back into the shared connector and the decoder.

\clearpage
\section*{LLM Usage Statement}
In this work, we used generative AI tools (ChatGPT) to assist with literature discovery, language editing, text condensation, and table formatting.
The authors reviewed and revised the AI-assisted material for accuracy and consistency with the implementation and experimental results. We take responsibility for the final content of this work, including its text, claims, references, and visual artifacts.

\phantomsection
\label{sec:references}
% References: BibTeX with the CVPR ieeenat_fullname style, as in our DeltaStreamer submission.

\clearpage
\renewcommand{\thesection}{S\arabic{section}}
\renewcommand{\theHsection}{S\arabic{section}}
\renewcommand{\thefigure}{S\arabic{figure}}
\renewcommand{\thetable}{S\arabic{table}}
\renewcommand{\theequation}{S\arabic{equation}}
\setcounter{section}{0}
\setcounter{subsection}{0}
\setcounter{figure}{0}
\setcounter{table}{0}
\setcounter{equation}{0}
\renewcommand{\theHfigure}{S\arabic{figure}}
\renewcommand{\theHtable}{S\arabic{table}}
\renewcommand{\theHequation}{S\arabic{equation}}
\linespread{1}\selectfont
\setlength{\textfloatsep}{20pt plus 2pt minus 4pt}
\setlength{\dbltextfloatsep}{20pt plus 2pt minus 4pt}
\addtocontents{toc}{\protect\setcounter{tocdepth}{3}}
\supplementfrontpage
% Supplement keeps the two-column format of the main text throughout; the complete
% record tables are split into column-sized chunks in the final section.
\raggedbottom
\setlength{\abovecaptionskip}{8pt}
\setcounter{topnumber}{10}
\setcounter{dbltopnumber}{4}
\setcounter{bottomnumber}{10}
\setcounter{totalnumber}{20}
\renewcommand{\topfraction}{.93}
\renewcommand{\bottomfraction}{.9}
\renewcommand{\textfraction}{.05}
\renewcommand{\floatpagefraction}{.65}
\makeatletter
\setlength{\@fptop}{0pt}
\setlength{\@fpsep}{12pt plus 2pt minus 2pt}
\setlength{\@fpbot}{0pt plus 1fil}
\makeatother
\section{Interpretation and scope}\label{app:scope_short}
\paragraph{How the appendix is organized.} The supplement mirrors the main line in four themes. \textbf{(A) Extended phenomenon and protocol:} across the released checkpoints, shrinking one visual input amplifies its answer-loss input gradient heterogeneously, since some models recover residual scale at the first block while others wait for a later context-mixing block (expanded released-model supplement, and the native four-checkpoint panel and scale scans). \textbf{(B) Mechanism:} the controlling variable is the forward gate value, not its derivative; the operator-specific gate factorials and residual trajectories show that restoring the forward value removes ten to twenty orders of magnitude in the SiLU-gated models, against three to five for cutting the derivative. \textbf{(C) Gradient route and multimodal interface:} a continuous visual feature enters the shared decoder at an image-dependent position, and the same forward collapse sets how the readout cotangent routes back ($\nabla_W\mathcal L=\sum_t g_t v_t^{\mathsf T}$) to the shared connector versus the decoder (adapter-route supplement and the first-readout/clip-mediation archives). \textbf{(D) Boundaries:} the natural 128-image census shows no visual token reaching the entry-epsilon reference, same-position text directions reproduce the amplification, and the retained-training outcomes serve as separate task controls. The following scope statement summarizes these boundaries; the detailed evidence appears in the supplements that follow.

\begin{figure}[!htb]
\centering\includegraphics[width=\linewidth]{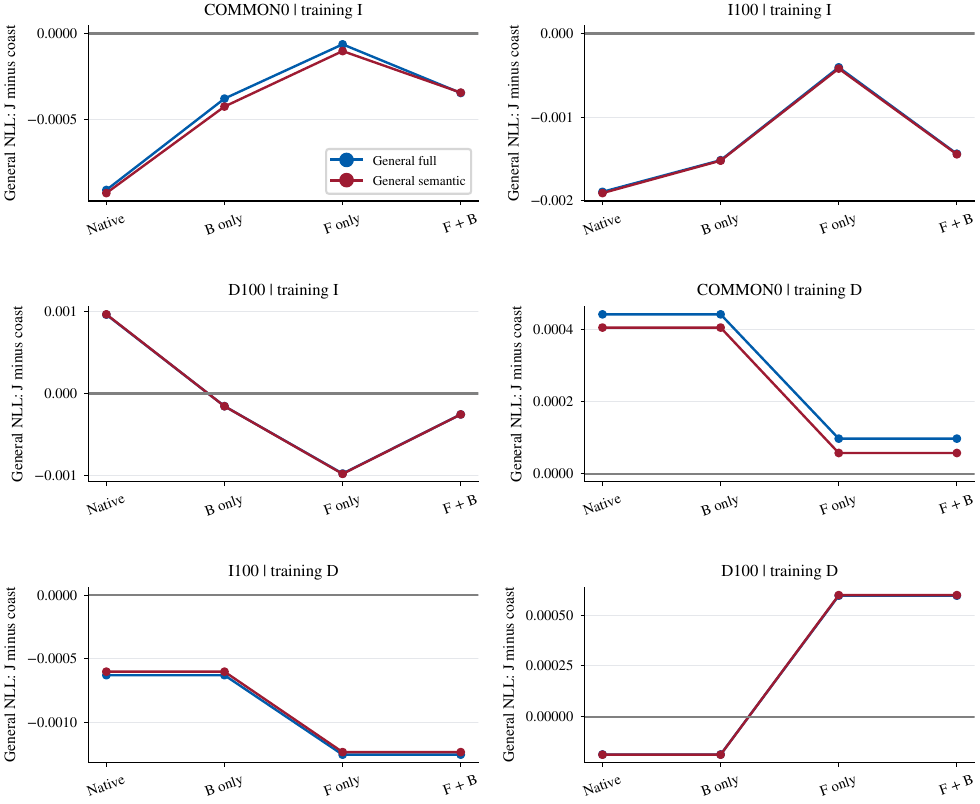}
\caption{\textbf{General-loss effects depend on the state and training view.} Native General functional losses after temporary updates, for all three states and both training views. I${=}$image, D${=}$description; F changes the training forward and B its local Jacobian. B-only image effects reverse sign across parent states.}\label{fig:nig0function}
\end{figure}

The scale scans and factorials use frozen released parameters and controlled replacement of one post-interface input. They measure answer-CE input VJPs together with the residual trajectory of the same run, and the adapter cohort follows the resulting cotangent into trainable parameters. The fixed 128-image panel measures the natural margin of every complete interface above the entry-epsilon reference. Same-slot lexical directions reproduce the faint-input response, which places the mechanism in the position and its readout. Gemma shows that a large gradient can accompany prompt residual recovery, so the recovery block is the diagnostic signal. All signed CE changes, zero controls and operator-specific negative controls are retained in full in the following sections.

\section{Adapter-cohort protocol}\label{app:adapter_routes}
\paragraph{Gradient route and multimodal interface.} This supplement supports the main-line claim that the multimodal interface is a gradient route, since a continuous visual feature enters the shared decoder at an image-dependent position, and the forward collapse that amplifies the input gradient also sets how the readout cotangent routes back ($\nabla_W\mathcal L=\sum_t g_t v_t^{\mathsf T}$) to the shared connector versus the decoder. It documents the adapter cohort and counterfactual controls behind the gradient-route panels.
Figure~\ref{fig:repairoutcomes}(d--g) uses the separate Nemotron-H-8B~\cite{nemotronh} text/code base with mature fixed visual features, a trainable FP32 visual projection $W$ and decoder LoRA~\cite{lora}. Base/input embeddings and base Mamba parameters are frozen; activations and upstream gradients remain live. COMMON0, I100 and D100 are related states of one parent. Image inputs and complete scene descriptions supervise fixed relation codewords together with the EOS target at the end of each sequence.

\begin{figure*}[!t]
\centering
\includegraphics[width=.32\textwidth]{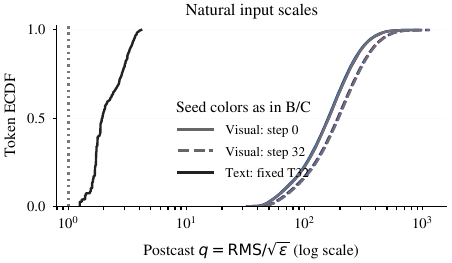}\hfill
\includegraphics[width=.32\textwidth]{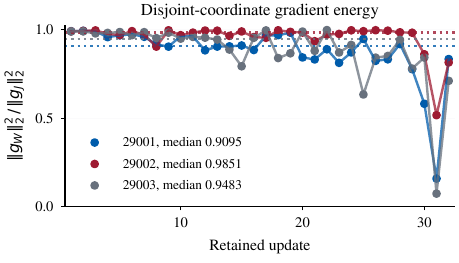}\hfill
\includegraphics[width=.32\textwidth]{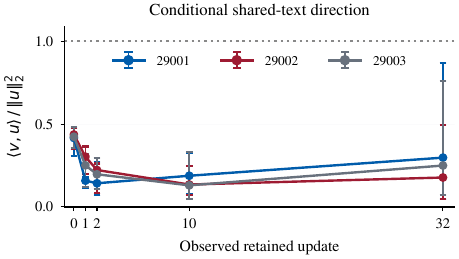}
\caption{\textbf{Finite visual gradients still change shared-update allocation.} \emph{Left}, natural input scales as a token ECDF of post-cast $q=\mathrm{RMS}/\sqrt\epsilon$. \emph{Middle}, disjoint-coordinate gradient energy across retained updates. \emph{Right}, the conditional shared-text direction across observed retained updates, with four-anchor ranges drawn as min--max. The census uses 935 images and 52,360 visual tokens per state, and all 96 retained updates clip with finite measured gradients.}\label{fig:fv0}
\end{figure*}

The depth comparison uses four related image-training anchors per state (original indices 4--7) and intervenes at blocks 0, 11 and 20. It records actual FP64 vector differences relative to the native parameter-gradient norm of the same group. The structurally empty upstream group at block 0 is omitted. Native forward values are retained while B-only selects the alternate local Jacobian of $N(y)$, changing the historical-readout and current-gate paths of the norm-after-gate operator used by this cohort. Upstream and downstream raw-array identity checks are retained in the frozen evidence; no full array is reconstructed from its norm.

The first-readout clipping/W-source comparisons use the separate anchor quartet (indices 0--3). They cross native/B-only W-gradient sources with the captured native/B-only FP32 clipping sequences at the same warm Adam state, including ordered rounding-correction multiplications. The four temporary updates and common zero-current coast use the original masks and clock. General full/semantic and scene-conditional losses are evaluated with the native decoder. At fixed clipping source, shared Adam/text identities are retained; first-readout General direct-W effects are zero. Crossed updates are deliberately unreclipped. Filled/open markers fix the other source to native/B-only; these are counterfactual controls on the same examples. All temporary updates are rolled back, with no retained model export.

The original parameter-gradient quartet and first-readout quartet are not pooled. Panels (a--c) instead use the released-checkpoint donor controls and gate factorials defined in Tables~\ref{tab:factorial_design} and~\ref{tab:repair_summary}. Their inputs, parameters and objectives are those of the released-model experiment; they do not share the adapter cohort's optimizer state or task. Complete source coordinates for the adapter panels and all signed added-panel values accompany the figure source.

\paragraph{Supplement roadmap.} This extended supplement follows the paper's main line. Its sections are grouped as: (A) the extended cross-model phenomenon and protocol, covering the expanded released-model comparison, the measurement conventions, the native and extreme-input responses and the residual-scale recovery locations; (B) the mechanism, where the six operator-specific gate factorials and the readout and accumulation details show that the forward gate value rather than its derivative controls the amplification; and (D) the boundaries, where the natural interface census finds no visual token at the entry-epsilon reference and the final section summarizes the evidence and its reproduction. The gradient-route and multimodal-interface details (C) are developed in the adapter-route supplement and the native four-checkpoint supplement that follow later in this appendix.

\section{Expanded released-model comparison}\label{app:expanded_protocol}
The expanded comparison adds complete published-model measurements while preserving the original four-model study and all earlier adaptation cohorts below. Eleven checkpoints have complete dense-grid measurements, with 128 native-image evaluations and four cases with thirteen radii in two directions (104 records per checkpoint). Each case has one numerical zero input represented by both direction labels, giving 100 distinct design inputs per checkpoint. The natural census covers the same eleven complete checkpoints. No missing gradient is replaced by zero. Six completed gate factorials contribute four cases times four arms, or 96 cells.
The checkpoint identifiers in the tables denote Qwen3.8-27B~\cite{qwen38}, Qwen3.5-4B~\cite{qwen35}, Qwen3-VL-2B-Instruct~\cite{qwen3vl}, Qwen2.5-VL-3B-Instruct~\cite{qwen25vl}, Qwen3.8-Flash-Next~\cite{qwen38flashnext}, GLM-5.3-Flash-BF16~\cite{glm5,glm45v}, MiMo-V2.5~\cite{mimov25} with its MiMo-V2 and MiMo-VL lineage~\cite{mimov2flash,mimovl}, Nemotron-3.5-Bolt-74B-A9B~\cite{nemotron35bolt,nemotron35super}, LFM3-VL-2B~\cite{lfm3vl,lfm2}, Gemma4-31B-it and Gemma4-12B-it~\cite{gemma4,gemma3}. DeepSeek-V4.1-Flash-1017~\cite{deepseekv41} with its V4 and V3 lineage~\cite{deepseekv4,deepseekv3} and MiniMax-M3~\cite{minimaxm3,minimax01} contribute the CORE40 grid only. Exact repository revisions and implementation sources are bound to the raw configuration files that each run recorded at launch.

The same 128 image files and four prelocked probes are reused. Questions, answers and actual preprocessing remain model-specific only where the native processor/template requires it; no answer or token stream is truncated. Actual visual counts, retained special markers, lexical direction source and target positions are preserved in the machine-readable context records. Native unhooked, merge-leaf and full-instrumentation comparisons retain their actual exported coverage: Gemma's three-call AA covers the first probe. The native-finite and input-graph checks are applied separately.

Complete-model qualification here concerns the image-conditioned text path, not unused audio or video routes. Gemma4-12B uses its released encoder-free visual patch embedding; the other pathways retain their native encoder/connector structure. Released constants and compute implementation must be distinguished. MiMo uses direct FP8-block dequantization~\cite{fp8} to FP32, retaining its official fused-QKV TP layout rather than rounding through BF16~\cite{bf16}. The other checkpoints retain the information in their published constants under declared FP32 reference paths. Some large-model references stream frozen blocks and instantiate temporary FP32 compute values. Bolt uses its declared differentiable torch Mamba2~\cite{mamba2}/norm reference. Hyperconnections~\cite{hyperconnections}, native visual side paths~\cite{deepstack} and multimodal positional inputs~\cite{qwen2vl,rope} remain active where present. No TF32 environment override was observed in any of these jobs, and every run records its full numerical configuration at launch for later replay.

Each model has an exact result, event stream, source, configuration, receipt and physically closed task reference. The immutable numeric snapshot reuses every earlier row without revision, then adds only the completed GLM gate factorial. It binds both the raw references and the independent reviews. The artifact index accompanying this manuscript gives exact paths and hashes without placing any local filesystem strings in the scientific tables.

\begin{table*}[t]\centering\small\setlength{\tabcolsep}{4pt}
\begin{tabular*}{\linewidth}{@{\extracolsep{\fill}}lcccccc@{}}
\toprule
Checkpoint & Visual path & Images & VJPs & $\epsilon$ & First attention & FP32 norm overflow\\\midrule
q38-27b & encoder/connector & 128 & 104 & 1e-06 & 3 & 0\\
q35-4b & encoder/connector & 128 & 104 & 1e-06 & 3 & 0\\
q3vl-2b & encoder/connector & 128 & 104 & 1e-06 & 0 & 0\\
q25vl-3b & encoder/connector & 128 & 104 & 1e-06 & 0 & 0\\
qwen38-flash-next & encoder/connector & 128 & 104 & 1e-06 & 3 & 0\\
glm53-flash & encoder/connector & 128 & 104 & 1e-05 & 3 & 0\\
mimo-v25 & encoder/connector & 128 & 104 & 1e-05 & 0 & 0\\
bolt35-74b & encoder/connector & 128 & 104 & 1e-05 & 7 & 40\\
lfm3-vl-2b & encoder/connector & 128 & 104 & 1e-05 & 2 & 0\\
gemma4-31b & encoder/connector & 128 & 104 & 1e-06 & 0 & 0\\
gemma4-12b & patch & 128 & 104 & 1e-06 & 0 & 0\\
\bottomrule\end{tabular*}
\caption{Complete dense-grid coverage and actual norm-reduction observations. Attention locations are zero-based configuration indices; block types differ across models.}\label{tab:expanded_coverage}
\end{table*}
\section{Measurement conventions}
Table~\ref{tab:coverage} summarizes the measured grids. All eleven full-model checkpoints retain their released visual pathway, an encoder and connector where present and the native encoder-free patch embedding in Gemma4-12B. The same 128 distinct image files are used by every model: 32 each from VQAv2~\cite{vqav2}, TextVQA~\cite{textvqa}, ChartQA~\cite{chartqa} and COCO captions~\cite{cococaptions}. Selection is deterministic from an existing public local training/development union, with image-byte deduplication. This fixed natural-input panel spans four common visual domains. Original questions and answers remain unchanged for every checkpoint.

The first hash-ordered image in each domain supplies the four scale probes. Each model applies its own native image processing and chat template, under a predeclared limit of at most 256 visual positions and 512 total tokens. Actual visual-token counts differ where native processing differs. Prompt token IDs must be an exact prefix of prompt-plus-answer IDs; the answer span is explicit and is neither truncated nor supplemented with extra EOS supervision.

\begin{figure}[!htb]
\centering\includegraphics[width=\linewidth]{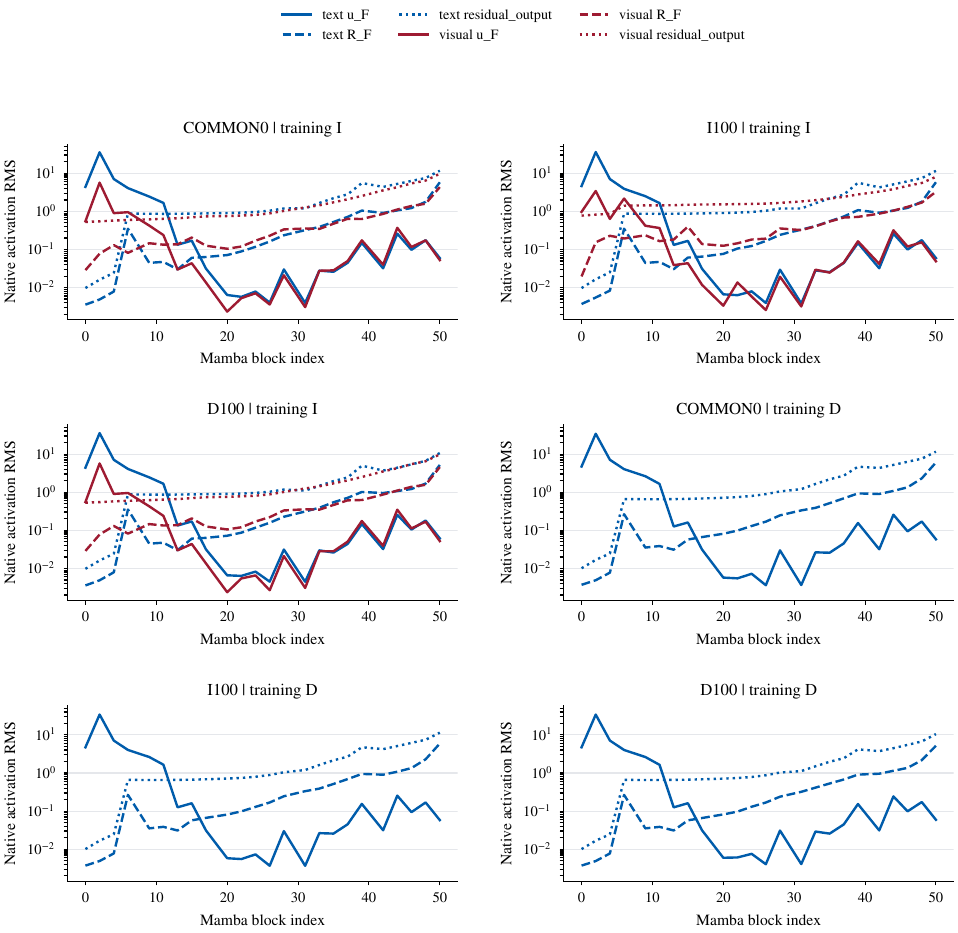}
\caption{\textbf{Small gated products coexist with nonzero normalized readout.} Native layer-depth RMS for $u_F=y\operatorname{SiLU}(z)$, $R_F=\operatorname{groupRMSNorm}(u_F)$ and the residual output. Curves are medians of four related examples.}\label{fig:nig0layers}
\end{figure}

All model weights are frozen (Appendices~\ref{app:expanded_protocol} and~\ref{app:rmm_protocol}). Computation uses declared FP32 reference paths, with per-model boundaries recorded. MiMo uses published FP8 constants dequantized directly to FP32, and other released constants retain their original information precision. Native replay checks retain their recorded coverage, and Gemma's three-call AA covers the first probe. No backward pass updates an encoder, connector or decoder parameter, and no optimizer step or new checkpoint is created at any point.

The scale intervention preserves image identity, question, answer, position and all remaining token values. Its radius is a controlled experimental input. The text-direction control changes only the direction used at that same slot, after which the radius is matched by the same numerical procedure. A response shared by the two directions shows that the tiny-amplitude effect follows the position and its scale rather than any visual-specific direction. Holding position, length and semantics fixed is what makes this comparison clean.

% Two aligned full-width rows; panels in a row share one height so nothing floats inside empty cells.
\begin{figure*}[!t]
\centering
\includegraphics[height=104pt]{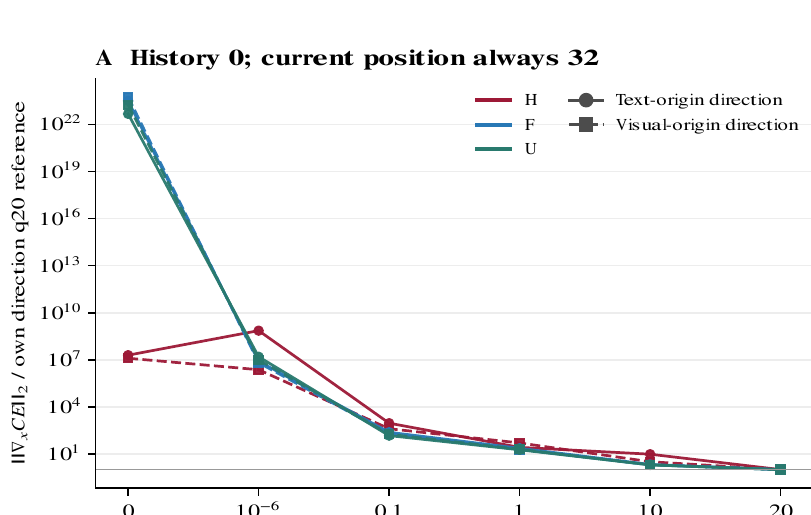}\hfill
\includegraphics[height=104pt]{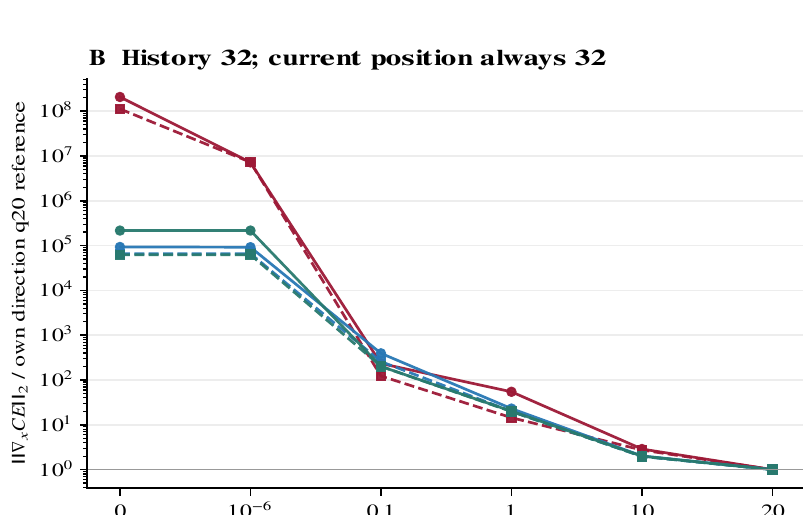}\hfill
\includegraphics[height=104pt]{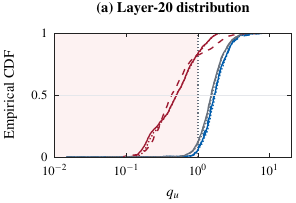}\\[4pt]
\includegraphics[height=71pt]{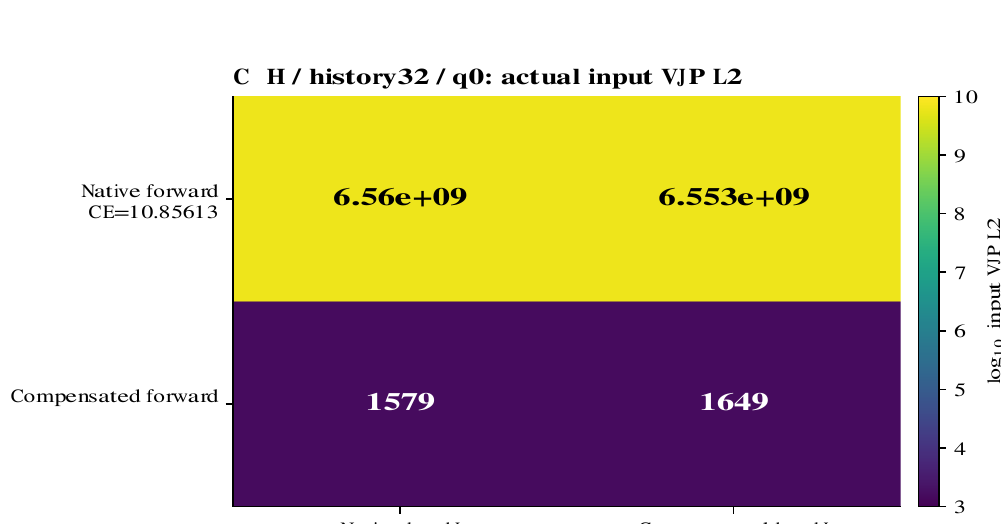}\hfill
\includegraphics[height=71pt]{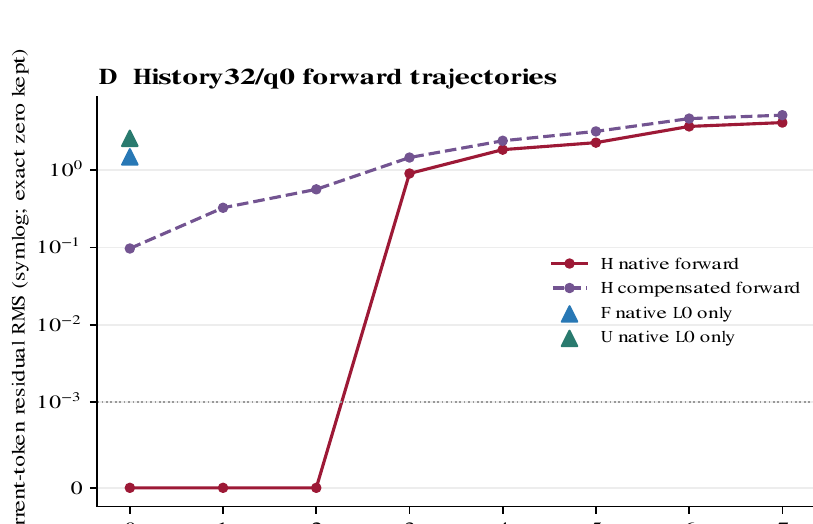}\hfill
\includegraphics[height=71pt]{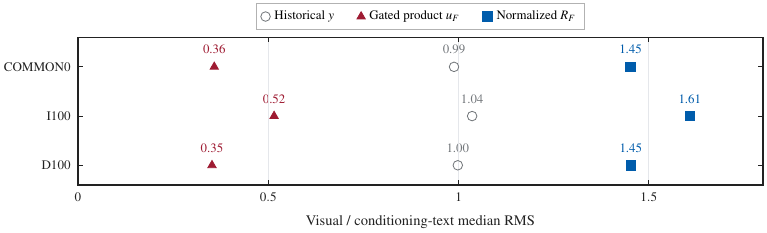}
\caption{\textbf{Normalization reverses the measured visual/text scale ordering, and recovery with lower sensitivity need not improve CE.} Panels A--D hold current position and scale fixed under local forward--Jacobian controls. A and B plot the input VJP against the fixed $q$ of the selected slot with history 0 and history 32. C gives the compensated CE of $11.10321$, worse than native, while the input VJP $L_2$ falls from $6.56\times10^{9}$ to $1579$. D gives the layerwise residual RMS under native and compensated forwards. Bottom right divides the visual median own-coordinate RMS by the conditioning-text median for each signal and state, with the dotted line at equal scale. Top right gives the layer-20 empirical CDF of $q=\mathrm{RMS}/\sqrt\epsilon$ for visual, image-text and description-text tokens, with $q\le1$ shaded.}\label{fig:scaleorder}\label{fig:readout}
\end{figure*}

The scan includes native amplitude, radii $1,10^{-3},\ldots,10^{-30}$ and zero. Native radii are individual reference points rather than a shared-radius median. Zero-input records from the two directions are retained but not counted as distinct numerical inputs. Complete scale records and zero controls appear in Appendices~\ref{app:rmm_scan} and~\ref{app:rmm_depth}. The secondary direction is an ordinary lexical embedding from the same prompt, normalized and placed at the same visual position. It controls direction while retaining position and the visual context, and the lexical vector is measured at the visual slot rather than at its own position.

Here $d$ is the input width and $\epsilon$ the actual first normalization epsilon. The census separately records continuous visual features, ordinary prompt text and retained special markers. Replaced image-placeholder IDs are not counted again as their lookup vectors. The $q=1$ reference indicates a scale relative to the entry epsilon of each model.

Layer hooks measure the intervened position's residual input/output and actual GDN readout. These measurements distinguish a small decoder input from a small internal branch and from its normalized output. When a model has additional visual side injections, they remain native. In particular, shrinking one Qwen3-VL merged slot does not scale its deepstack pathways or remove all image information.

\section{Native and extreme-input responses}\label{app:expanded_scale}

Main Figure~\ref{fig:natural} retains the positive-radius visual scans for every complete checkpoint. Every panel uses all four fixed cases; the light curves and envelopes show the observed variation across the four fixed cases. The following tables retain native and exact-zero controls.

Every native and $10^{-30}$ response is listed separately for the visual and same-position lexical directions. The numerical leaf is created after rescaling, so the rescaling Jacobian is not included. The loss is answer-only causal teacher-forced CE. Different examples and conditions have different output loss cotangents; each entry is therefore an input VJP under its own example cotangent. Full thirteen-radius records, including exact zeros and measured FP32 norm flags, are retained as 1144 rows in the artifact. All gradient coordinates are finite; Bolt's overflow flags concern only FP32 reductions of finite coordinates. Small positive input coordinates whose FP32 squared sums underflow are recorded separately from exact zeros in every table and in the CSV export.

\begin{figure}[!htb]
\centering\includegraphics[width=\linewidth]{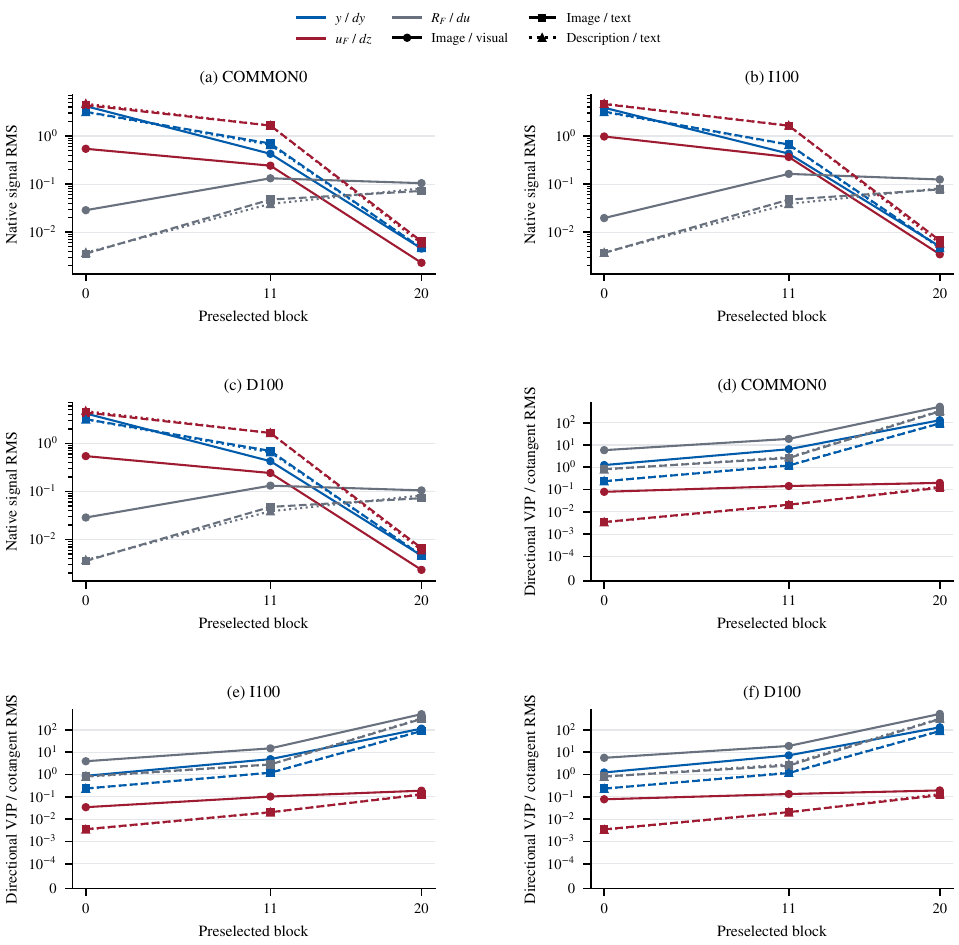}
\caption{\textbf{Native signal and directional-cotangent summaries at the three preselected depths.} (a--c) Native own-coordinate RMS for $y,u_F,R_F$; (d--f) directional VJP RMS divided by the output-cotangent RMS for $dy,dz,du$. Markers are medians over four related examples and whiskers their min--max.}\label{fig:nig2depthsummaries}
\end{figure}
\section{Recovery block locations}\label{app:expanded_depth}
Recovery is the first recorded block whose selected residual RMS is at least the square root of that model's entry epsilon. This simple forward reference applies uniformly to every model. All branches and full coordinate shapes remain in the layer export for hyperconnected models. In the hybrid checkpoints this location matches the first attention block. Bolt has four Mamba and three MoE blocks before attention, so a block index counts different operators in different checkpoints, as Table~\ref{tab:readoutorigin} details.
\section{Six operator-specific gate factorials}\label{app:expanded_gate}
Each study patches its actual first readout multiplier at input L2 norm $10^{-30}$. O/R selects original or same-case native-donor forward value; K/C selects identity or zero patch Jacobian. A custom-autograd operator returns the donor exactly, avoiding cancellation in a stop-gradient algebraic expression. Keep/cut forward logits and CE match byte-exactly within the same forward condition. All other forward paths remain native. Restoring a forward value also changes the later states and the CE cotangent against which the response is measured, so the four arms differ in more than one derivative.

\begin{figure*}[!t]
\centering\includegraphics[width=.9\textwidth]{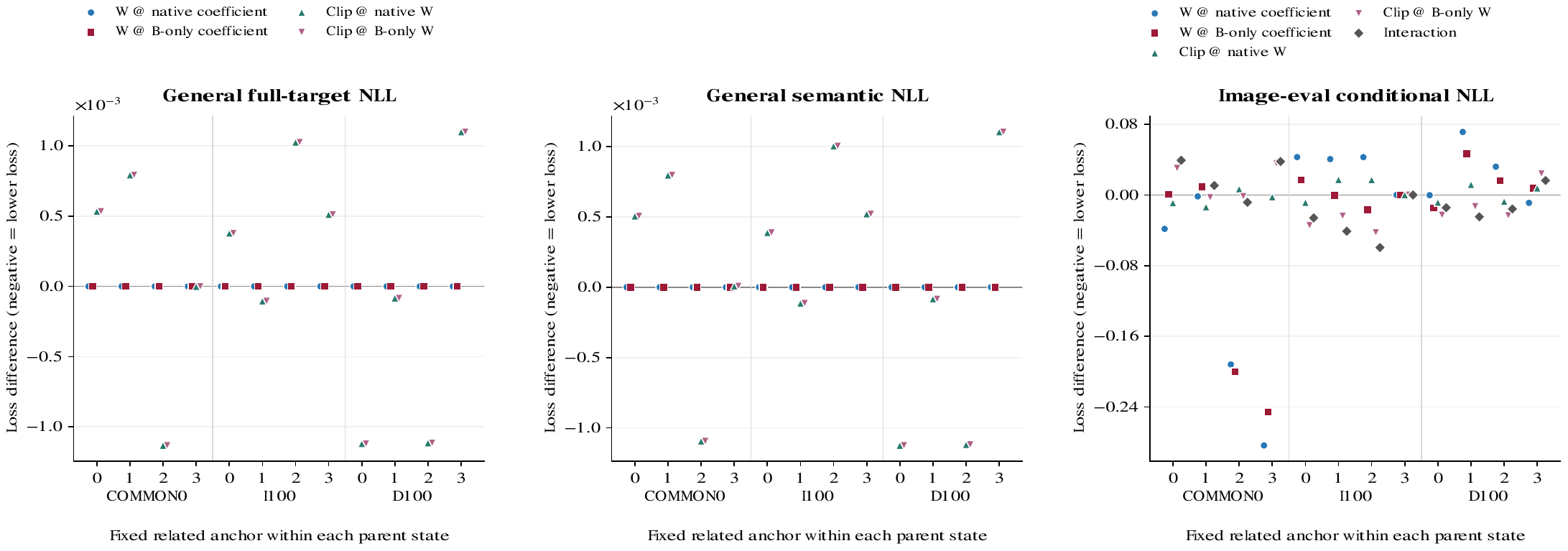}
\caption{\textbf{Fixed-coefficient replay localizes the indirect clipping route.} First-layer mediation replay with the W-gradient source and the actual FP32 clipping sequence crossed under the same warm Adam state. Cells NN/BN/NB/BB list the W-gradient source first and the clipping source second, and General W effects and interactions are exactly zero. Twelve of 48 crossed cells exceed norm~1 and are deliberately unreclipped.}\label{fig:nig1}
\end{figure*}

The two original Qwen models use per-head normalization~\cite{rmsnorm} of historical readout followed by SiLU gating~\cite{gateddeltanet,silu}. Bolt applies grouped normalization after the SiLU-gated product (group width 1024, epsilon $10^{-5}$), the Mamba2 order~\cite{mamba2,nemotronh}. LFM patches the signed linear C branch multiplying a short convolution~\cite{gatedconv,lfm2}; it has no corresponding gate epsilon and is not renamed GDN. Flash and GLM use sigmoid readout gating~\cite{gatedattention} and preserve their hyperconnections~\cite{hyperconnections} and other native branches. GLM's original gate activation is $0.5$ in all four cases, and native restoration raises its input VJP in two cases and lowers it in two. In both sigmoid-gated models restoration changes sensitivity by at most a factor of about two. The operator distinctions are part of the result.

\section{Donor magnitude versus content}\label{app:donor_controls}
At the same faint-input state ($r=10^{-30}$) we replace the first-GDN gate preactivation with controlled donors that hold magnitude fixed while removing native content, and separately restore the readout output directly. All arms are frozen-parameter input-VJP measurements with no optimizer; medians are over the four fixed probes. Reductions are relative to the unrestored O/K baseline.
\begin{table*}[!t]\centering\small\setlength{\tabcolsep}{4pt}
\begin{tabular*}{\linewidth}{@{\extracolsep{\fill}}lccc@{}}\toprule
Model & Donor arm & Median $\|g_t\|_\infty$ & $\times$ reduction vs O/K\\\midrule
Qwen3.8-27B & O/K (unrestored) & $2.64\times10^{12}$ & $1$\\
Qwen3.8-27B & O/C (cut derivative only) & $2.72\times10^{9}$ & $9.7\times10^{2}$\\
Qwen3.8-27B & Native R/K & $1.63$ & $1.6\times10^{12}$\\
Qwen3.8-27B & Random, matched norm & $17.1$ & $1.5\times10^{11}$\\
Qwen3.8-27B & Shuffled native coords & $14.9$ & $1.8\times10^{11}$\\
Qwen3.8-27B & Partial $0.25/0.50/0.75$ & $5.7/19.3/3.4$ & $\sim\!10^{11\text{--}12}$\\
Qwen3.8-27B & Readout output restored & $2.08\times10^{2}$ & $1.3\times10^{10}$\\\midrule
Qwen3.5-4B & O/K (unrestored) & $2.25\times10^{11}$ & $1$\\
Qwen3.5-4B & O/C (cut derivative only) & $2.99\times10^{8}$ & $7.5\times10^{2}$\\
Qwen3.5-4B & Native R/K & $37.8$ & $6.0\times10^{9}$\\
Qwen3.5-4B & Random, matched norm & $121.6$ & $1.9\times10^{9}$\\
Qwen3.5-4B & Shuffled native coords & $218.3$ & $1.0\times10^{9}$\\
Qwen3.5-4B & Partial $0.25/0.50/0.75$ & $71.6/142/148$ & $\sim\!10^{9}$\\
Qwen3.5-4B & Readout output restored & $5.04\times10^{2}$ & $4.5\times10^{8}$\\
\bottomrule\end{tabular*}
\caption{Donor-control arms at $r=10^{-30}$ for the two GDN checkpoints, giving the median input VJP over the four fixed probes and the reduction relative to the unrestored O/K baseline.}\label{tab:donor_controls}
\end{table*}
Cutting the derivative (O/C) reduces the amplification by only $\sim\!10^{3}$, whereas every arm that supplies a healthy-magnitude forward value, whether native, random, shuffled, partial or a directly restored readout, reduces it by about eight to twelve orders of magnitude. A random or coordinate-shuffled donor, which carries no native visual direction, removes nearly as much as the native donor (within about one order of magnitude). The controlling quantity is therefore the magnitude of the forward gate value, not restoration of the specific visual content; the native donor's residual $\sim\!10\times$ advantage indicates a smaller content-dependent component. Both GDN checkpoints contribute qualified completed-probe events (128-image census, four scale probes and the full donor factorial).

\section{Readout and context access}
The computation has an asymmetry that is important for interpreting a multimodal prompt. An image supplies many visual positions, and the surrounding sequence can still contain normal-scale representations when one selected position is made faint. The historical state therefore need not be empty. Nevertheless, the contribution that reaches the current residual can be small because it is multiplied by a factor generated from that current position. The experiment keeps the surrounding context present precisely so that a missing readout can be distinguished from the removal of the context that the decoder could otherwise read.

This connects the scale intervention to the measured block sequence. In Qwen, three GDN blocks precede the first attention block; the faint-input residual recovers at block~3. Bolt has a longer preceding sequence, with four Mamba and three MoE blocks before recovery at block~7. LFM recovers at block~2. These different delays identify where a context-dependent contribution becomes available in each released computation. The later attention block is an observed recovery location, while the earlier gate patch tests whether that delay can be changed without replacing the checkpoint.

\begin{table}[t]\centering\small
\setlength{\tabcolsep}{4pt}
\begin{tabular*}{\linewidth}{@{\extracolsep{\fill}}lccc@{}}\toprule
Checkpoint & Readout multiplier & Value at 0 & Recovery\\\midrule
Qwen3.8-27B & SiLU & 0 & 3\\
Qwen3.5-4B & SiLU & 0 & 3\\
Bolt-74B & SiLU & 0 & 7\\
LFM3-VL-2B & Linear & 0 & 2\\
Flash-Next & Sigmoid & $1/2$ & 0\\
GLM-Flash & Sigmoid & $1/2$ & 0\\\bottomrule
\end{tabular*}
\caption{Current-token multipliers and observed recovery in the six factorial checkpoints. The origin values describe the multiplier, not every block output. Recovery is the first zero-based block crossing the entry-epsilon reference in all four faint-input examples. Normalization order remains operator-specific.}\label{tab:readoutorigin}
\end{table}

Table~\ref{tab:readoutorigin} connects that trajectory to the native multiplier. A SiLU or linear branch~\cite{silu,gatedconv} can suppress a bounded history as its current input becomes small. A sigmoid branch~\cite{lstm,gatedattention} has a nonzero value at the origin. The difference is visible in Flash and GLM, whose original residuals already recover in the first block, and restoration does not produce the same large separation between trajectories. This comparison explains why a generic label such as hybrid architecture is less predictive than the particular readout factor and the resulting residual evolution.

The multimodal interpretation follows the actual data path. A visual connector determines the vector delivered at the selected image position, while a current-token readout determines how that position accesses the context carried by earlier positions. The two components act consecutively, rather than providing competing explanations for the same quantity. The interface specifies the input to the readout; the decoder specifies how its scale affects recovery. Gate restoration isolates the second operation by retaining the released visual pathway, the surrounding image tokens and the answer objective. Across the affected checkpoints, this controlled change permits context to reach the residual earlier and changes the backward response in the same computation.

\begin{figure*}[!t]
\centering
\includegraphics[width=.49\textwidth]{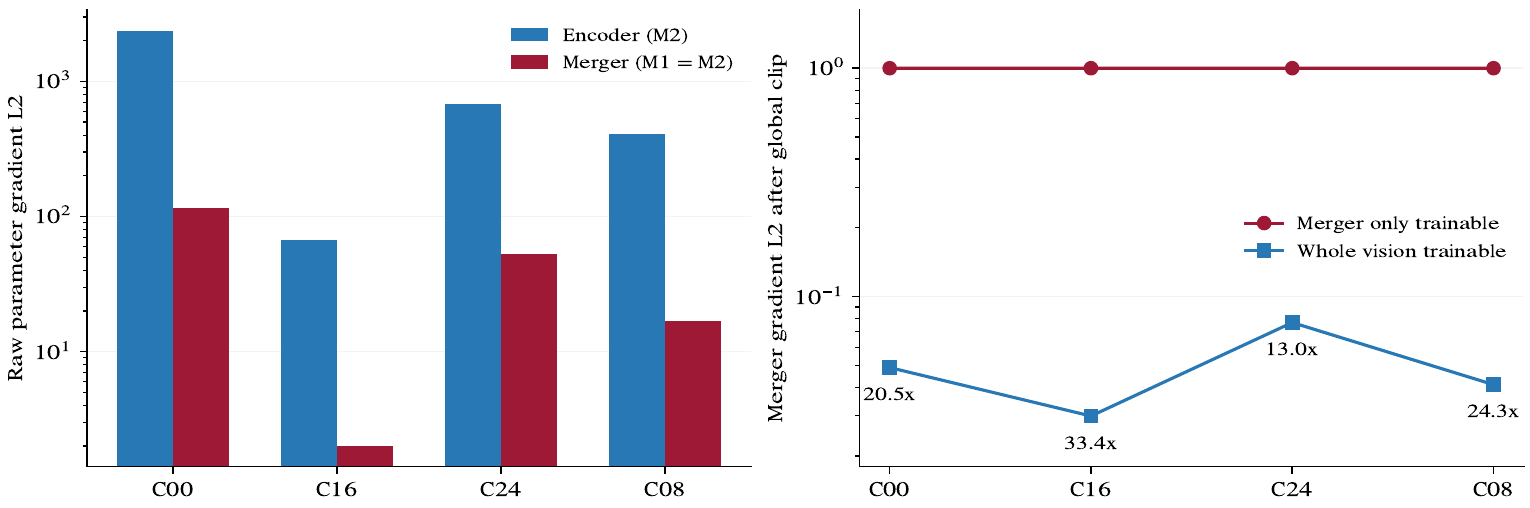}\hfill
\includegraphics[width=.49\textwidth]{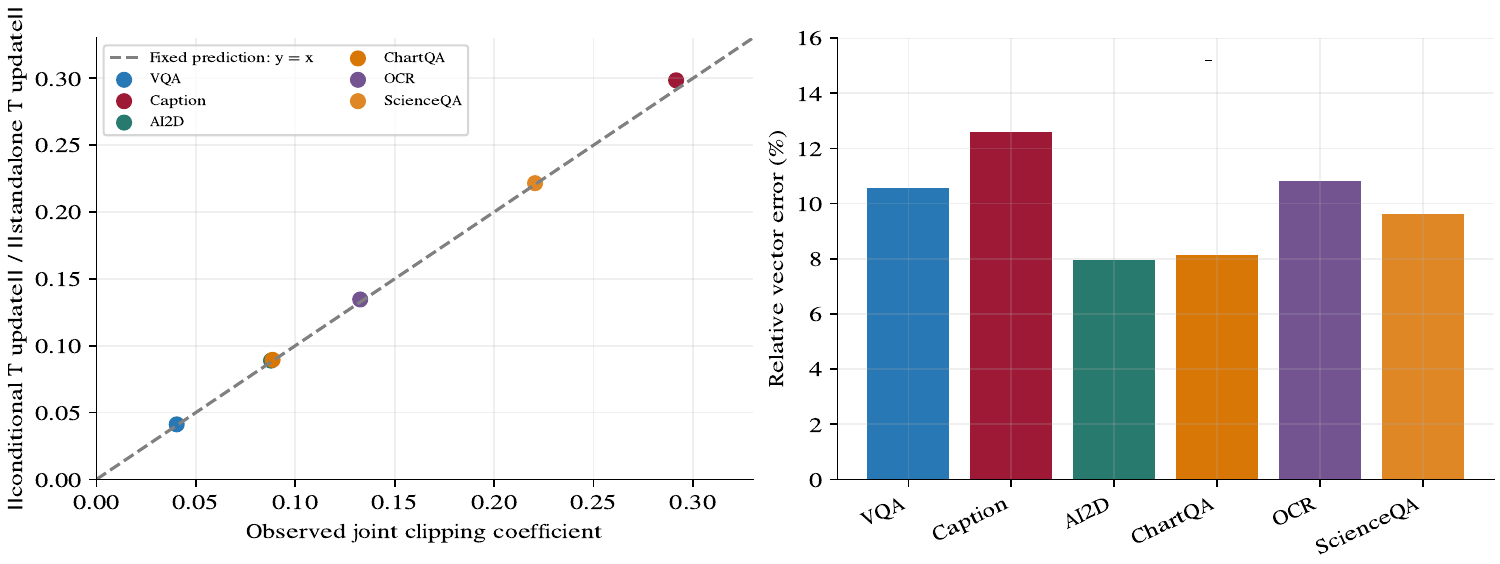}
\caption{\textbf{A shared clipping budget couples parameter groups.} \emph{Left}, the budget changes when an additional gradient path participates, although forward values and raw merger gradients are unchanged; four fixed real images, frozen decoder, zero optimizer steps, global cap~1. \emph{Right}, a posthoc coefficient prediction keeps close norm agreement and cosine $.992$--$.997$ across six fixed pairs at one warmed Adam state while retaining an 8--13\% vector error.}\label{fig:paths}\label{fig:prediction}
\end{figure*}

With image-conditioned context fixed, gate restoration changes when existing information reaches the residual. The paired forward and backward measurements identify this readout computation together.

This distinction also determines the loss interpretation. The supplied target span can have different native likelihood across checkpoints, so an absolute gradient difference reflects the target as much as the Jacobian. A common model state and complete factorial are needed to localize a path. Across checkpoints we report the realized response itself and native-relative amplification, retaining each example's CE rather than treating equal prompts as equal loss cotangents. The natural census separately records what the released interface produces before any numerical replacement.

A visual position participates in two computations with different roles. Upstream, the visual pathway constructs its representation from an image. Downstream, the language decoder mixes that representation with the rest of the prompt. The current-token multiplier lies in the latter computation. It can attenuate a historical readout even though the history was formed from normal-scale context. This is why measuring the interface amplitude alone does not describe the forward response, and only the residual trajectory shows whether the decoder has supplied a recovered context signal.

The combined observations then have a specific interpretation. The source of the selected vector is visual; its sensitivity depends on the shared decoder's context-readout computation; and the gate intervention changes whether that existing context restores the residual. This interface-to-readout account explains the measured response without requiring every multimodal checkpoint to share the same frontend or the same gate operator.

\section{Natural interface amplitudes by role}\label{app:expanded_natural}
The table reports actual token denominators over 128 fixed images per interface. Counts are token-level denominators over the fixed panel. The threshold is the actual input RMS divided by the square root of entry epsilon. Continuous visual features, ordinary prompt text and retained special-marker lookup values are distinct roles; an image placeholder replaced by a visual feature is not counted again as its lookup row. All visual $q\le.1$ and exact-zero counts are also zero. Domain-specific denominators are kept for every checkpoint in the numeric CSV export of the census.
\begin{figure*}[!t]
\centering
\includegraphics[width=.38\textwidth]{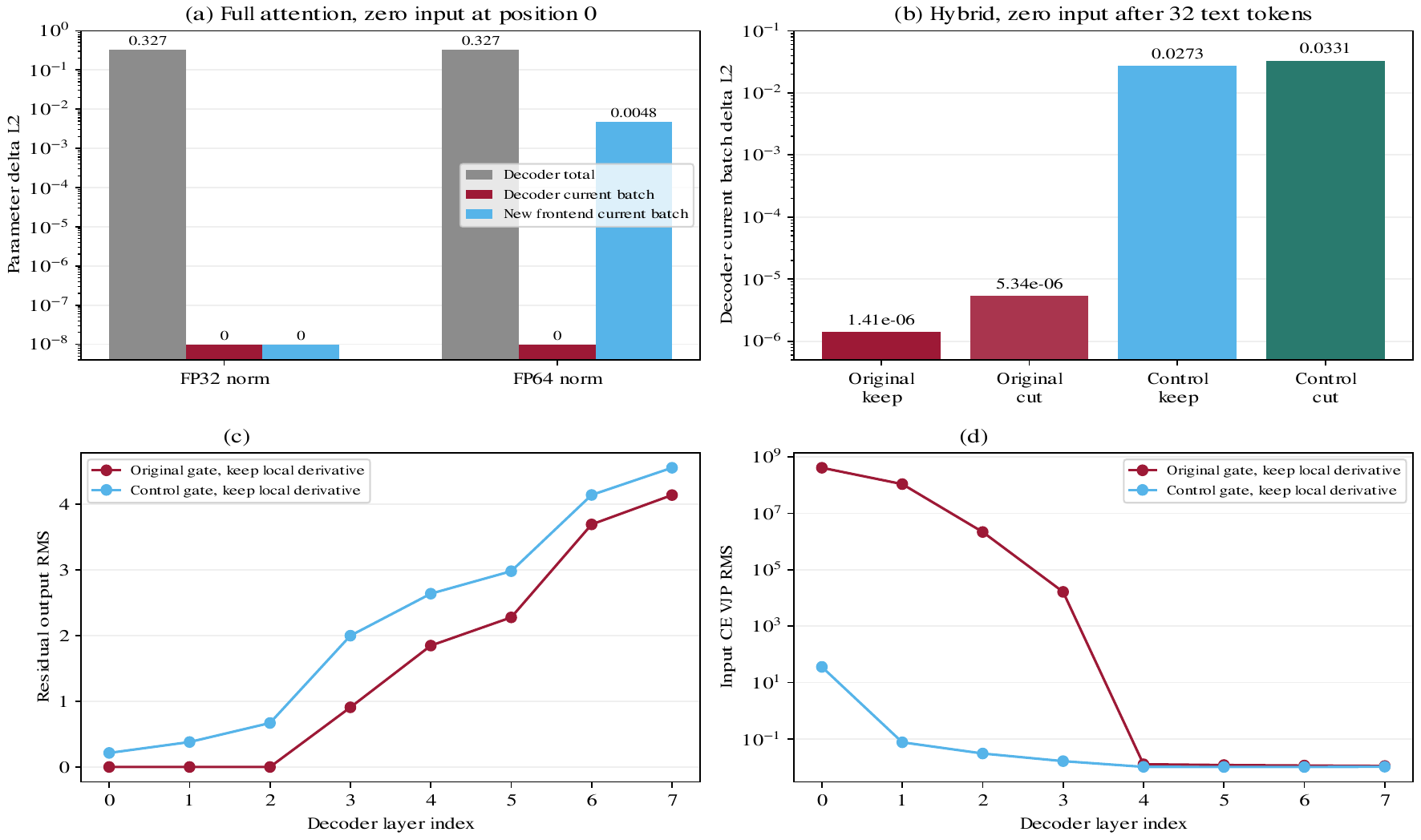}\hfill
\includegraphics[width=.59\textwidth]{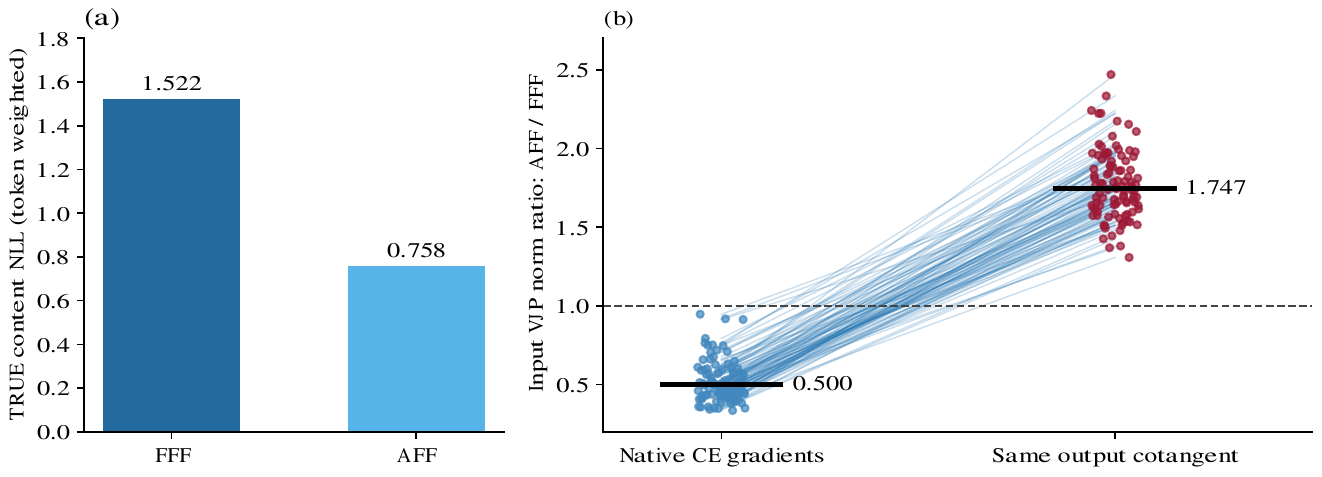}
\caption{\textbf{Total movement can hide a lost batch, and a fixed cotangent reverses the gradient ordering.} \emph{Left}, warmed-Adam parameter movement conceals the loss of current-batch influence, with zero bars drawn at a plotting floor; gate compensation changes probe CE from $10.86$ to $11.38$. \emph{Right}, native CE input-gradient norms decrease while same-output-cotangent input VJP norms increase after the empirical-global substitution, for (a) the correct-content loss and (b) the two gradient comparisons.}\label{fig:warm}\label{fig:c58}
\end{figure*}

\section{Evidence boundaries}\label{app:expanded_limits}
The new comparison establishes repeated conditional readout effects in several released model families. Within every affected checkpoint the gate factorial isolates the readout as the controlling variable, the same-slot lexical control places the effect in the position, and the natural panel measures how far each interface sits from the floor. Gemma's large input VJP with immediate residual recovery is retained as a counterexample to using magnitude alone as the mechanism. Flash and GLM are positive boundary controls for nonzero sigmoid-gated readout, rather than discarded hybrid results.

The following original four-model supplement is preserved for the full original scale curves, natural distributions, factorials and source definitions. Its four-model statements refer to that earlier cohort. The subsequent historical adaptation supplement retains all 34 original themes, complete signed tables and the task controls. A manuscript-level evidence index binds the immutable numeric snapshot, its parent and the added GLM review. Reproduction of figures reads only the CSV exports and runs no model weights, GPU jobs or autograd measurements.

% New native four-checkpoint supplement; legacy appendix is included separately.
% Signpost: this supplement follows the paper's main line. It opens with the
% extended cross-model phenomenon and protocol (A), then the within-checkpoint
% gate mechanism and recovery trajectories (B), and closes with the boundary
% controls: natural census, same-position text/zero controls and negative
% results (D). The historical adaptation and gradient-route archives are
% appended at the end of this file.
\paragraph{Supplement roadmap.} This native four-checkpoint supplement mirrors the main line in four parts: (A) the native panel, protocol and same-position scale scans establish the cross-model phenomenon; (B) the preactivation gate factorial and full residual trajectories isolate the forward readout mechanism; (C) the gradient-route and multimodal-interface protocol is detailed in the appended adapter-route and historical supplements; and (D) the natural census, same-position zero/text controls and scope statement bound the result. Sections below are ordered A, B then D; the appended legacy archive carries the C and extended-D material.

\section{Native checkpoints and protocol}\label{app:rmm_protocol}
The new experiment uses four released vision--language checkpoints with their own vision encoders, mergers and language decoders. We abbreviate Qwen3.8-27B~\cite{qwen38} as H27, Qwen3.5-4B~\cite{qwen35} as H4, Qwen3-VL-2B-Instruct~\cite{qwen3vl} as A2, and Qwen2.5-VL-3B-Instruct~\cite{qwen25vl} as A3. H27 and H4 belong to the Qwen Gated DeltaNet (GDN) family~\cite{gateddeltanet,qwen3}, and the expanded comparison adds the Mamba-based~\cite{mamba} Nemotron-3.5-Bolt-74B-A9B. The sequence mixers of A2/A3 are attention, while their MLPs still contain gates. The older custom Nemotron visual adapter and the artificial small models in the archive are separate studies outside this native four-checkpoint panel.

\paragraph{Actual model and numerical configuration.}
All parameters, including the released encoder and merger, are frozen. Only an independent decoder-interface input leaf receives gradients; no parameter gradients, optimizer, weight decay or retained update are computed. Computation uses FP32 parameters/activations, TF32 disabled, math SDPA, evaluation mode and no autoregressive cache. FP64 is used to accumulate diagnostic norms, not to run the network. Transformers~\cite{transformerslib} is version 5.8.1 and PyTorch~\cite{pytorch} is 2.11.0+cu128. GDN convolution/recurrence and gated normalization use the explicitly recorded PyTorch reference implementations. Thus ``native'' denotes the released checkpoint, its visual interface and unchanged reference forward. The Qwen GDN operator normalizes history before multiplying by SiLU: $R=N_\epsilon(y)\odot\operatorname{SiLU}(z)$.

\begin{table*}[!t]\centering\small
\setlength{\tabcolsep}{4pt}
\begin{tabular*}{\linewidth}{@{\extracolsep{\fill}}lccccccc@{}}
\toprule
Model & Params (B) & $d$ & Blocks & GDN & Attn & Vision DS & Config SHA prefix\\\midrule
H27 & 27.357 & 5120 & 64 & 48 & 16 & -- & \texttt{191e0af23210}\\
H4 & 4.539 & 2560 & 32 & 24 & 8 & -- & \texttt{ddc63e1c717a}\\
A2 & 2.128 & 2048 & 28 & 0 & 28 & 5,11,17 & \texttt{bec4b3d446ef}\\
A3 & 3.755 & 2048 & 36 & 0 & 36 & -- & \texttt{7ed3eed5be69}\\
\bottomrule\end{tabular*}
\caption{Actual loaded parameter counts and configurations. H27/H4 repeat three GDN blocks followed by attention; their first GDN is block 0 and first attention block 3. A2 retains visual deepstack features extracted at vision-encoder indices 5/11/17; these are not decoder-block indices. Deepstack inputs~\cite{deepstack} and native MRoPE~\cite{qwen2vl}/position information remain active. All first decoder normalization floors are $\epsilon=10^{-6}$. Full configuration and implementation hashes are archived.}\label{tab:rmm_models}
\end{table*}

\paragraph{Fixed natural diagnostic panel.}
The same 128 distinct image byte hashes are used for all models: 32 each from everyday VQA (VQAv2~\cite{vqav2}), scene text (TextVQA~\cite{textvqa}), charts (ChartQA~\cite{chartqa}) and captions (COCO~\cite{cococaptions}). Images come from the existing training/development union, with 105 source rows labelled train, 17 validation and 6 val. Within the fixed domain order, candidates are sorted by image SHA256 and source row ID; global byte-hash duplicates are removed before taking the first 32 per domain. Questions and answers are retained, and the first preselected example per domain supplies four probes. Selection precedes GPU outcomes. The full manifest fixes image bytes, source split/revision, question, answer and probe IDs; no case is dropped or replaced on the basis of its measured result.

Each model uses its actual processor and chat template. The native patch/merge-aligned resize policy permits at most 256 visual tokens and rejects total sequences above 512 rather than truncating them. H27/H4/A2 use patch 16, merge 2 and a 4,096--262,144 pixel budget; A3 uses patch 14, merge 2 and 3,136--200,704 pixels. Token counts may therefore differ between models. The processor-tokenized prompt must be an exact prefix of prompt-plus-answer; every answer-suffix token is supervised with mean CE, at its preceding logit position. There is no separately added EOS-loss component. Native templates, target IDs and all actual visual positions are recorded. Absolute teacher CE under this fixed target and resize convention is a local sensitivity objective.

\paragraph{Numerical qualification and workload.}
One completely unhooked reference forward per checkpoint is compared with its instrumented normal-input forward. Each of the four probes also repeats the normal input with instrumentation off/on. All 16 logit and input-gradient comparisons are byte-exact, and the separate unhooked comparisons pass. All 128 natural forwards per checkpoint have finite CE, inputs and observed nodes. The complete experiments finish on one H200 per checkpoint. Table~\ref{tab:rmm_runtime} reports actual counts and memory; pilot work is separate from formal work. A two-case pilot costs 27F/24B for each hybrid and 19F/16B for each attention model. Formal work totals 996F/480B, with zero optimizer steps. All scale-probe values and both the naive FP32 squared-norm reduction and actual PyTorch FP32 input-gradient norm remain finite.

\begin{table*}[!t]\centering\small
\setlength{\tabcolsep}{4pt}
\begin{tabular*}{\linewidth}{@{\extracolsep{\fill}}lccccccc@{}}
\toprule
Model & F & B & Stream rows & Census images & Probes & Peak alloc. GB & Peak reserv. GB\\\midrule
H27 & 257 & 128 & 254 & 128 & 4 & 128.586 & 128.732\\
H4 & 257 & 128 & 254 & 128 & 4 & 24.466 & 24.597\\
A2 & 241 & 112 & 242 & 128 & 4 & 9.859 & 9.888\\
A3 & 241 & 112 & 242 & 128 & 4 & 17.290 & 17.618\\
\bottomrule\end{tabular*}
\caption{Completed formal workloads; GB denotes $10^9$ bytes. The 512 model--image census exposures reuse the same 128 distinct images in all four models. Model parameters remain frozen during every backward. Source, panel and receipt identities, successful service completion and physical release are checked before the final readout.}\label{tab:rmm_runtime}
\end{table*}

\section{Same-position scale scans}\label{app:rmm_scan}
For the first native continuous visual position $t>0$, write its original vector as $v$ and $r=\|x_t\|_2$. The primary replacement is $x_t(r)=r\,v/\|v\|_2$; all other positions, the target and native position/mask/deepstack inputs are retained. A second direction is a nonspecial alphanumeric-containing prompt-token embedding from the same context, placed at that same visual position with the same L2 radius. It controls direction while holding the position fixed. The replaced full input is detached and cloned before numerical replacement, then made an independent leaf \emph{after} scaling. Consequently the measured derivative is $\partial L/\partial x_t$ at the realized input, without any contribution from a scaling-map Jacobian.

% 2 x 2 of the four NLL panels (conditional, EOS, General full, General semantic); the code-mass panel is omitted.
\begin{figure}[!htb]
\centering
\includegraphics[width=.49\linewidth]{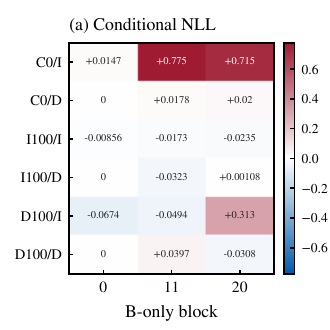}\hfill
\includegraphics[width=.49\linewidth]{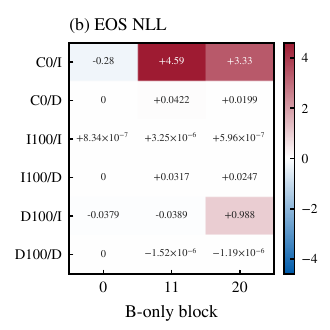}\\[2pt]
\includegraphics[width=.49\linewidth]{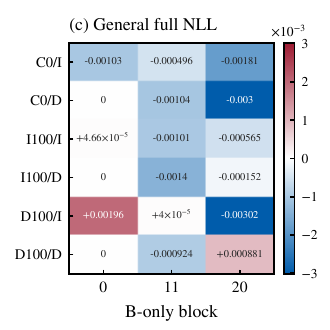}\hfill
\includegraphics[width=.49\linewidth]{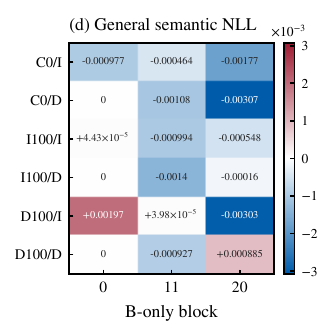}
\caption{\textbf{Changed gradients do not imply uniform content gains.} Signed (a) conditional-code, (b) EOS, (c) General full and (d) General semantic NLL effects. Each cell is (B-only $J$ update $-$ coast) $-$ (native $J$ update $-$ coast) under the native decoder, with blue lower loss and red higher.}\label{fig:nig2function}
\end{figure}

\begin{figure*}[!t]
\centering\includegraphics[width=.78\textwidth]{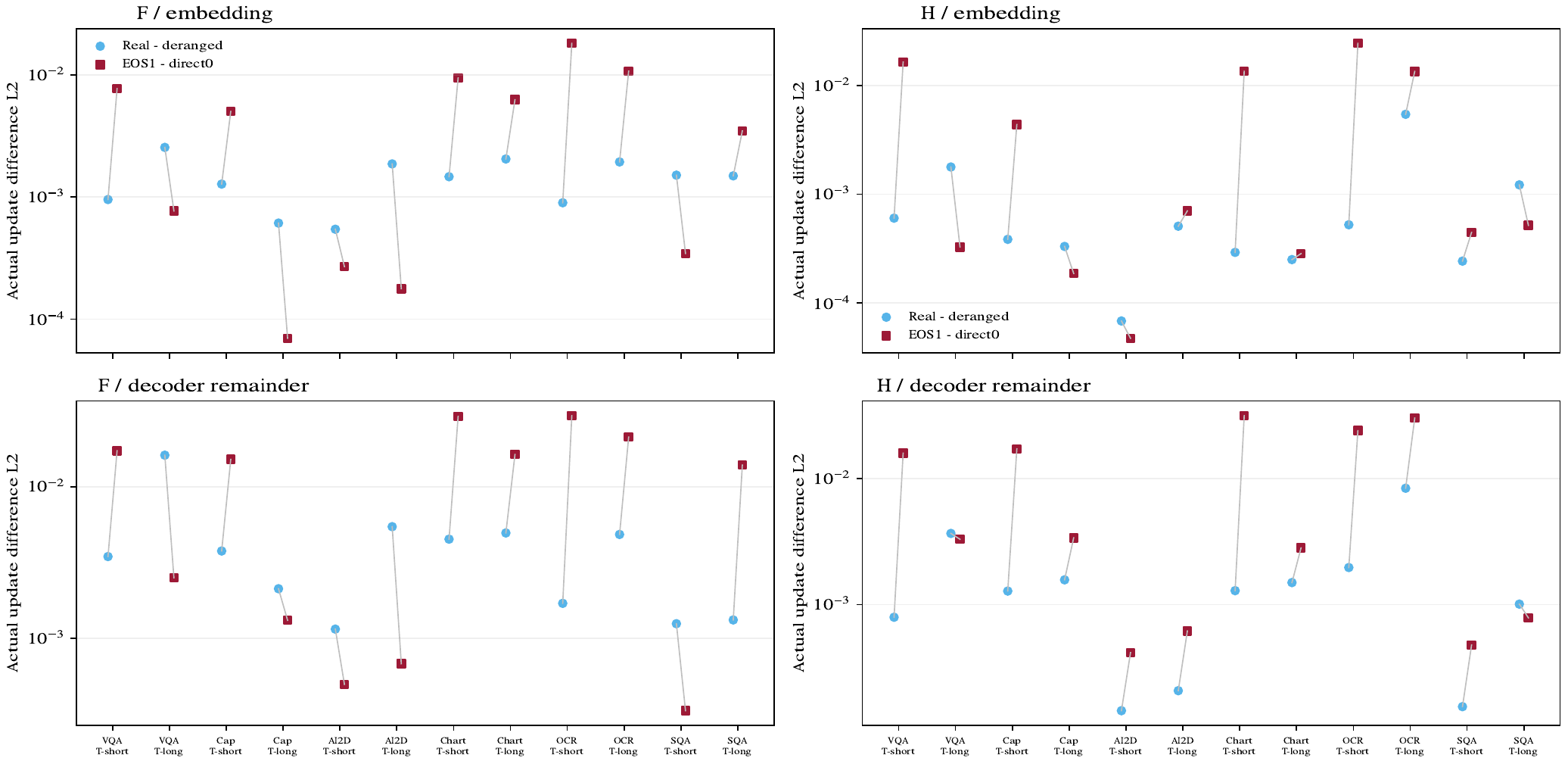}
\caption{\textbf{Target and association choices change local updates.} At checkpoint~1000, EOS exceeds image update size in 7/12 embedding and 7/12 remaining-group F cases, against 8/12 and 10/12 H cases. Columns use different trained states and the short and long strata use different samples.}\label{fig:targets}
\end{figure*}

Each direction uses 13 requested conditions, namely native visual magnitude, $1,10^{-3},\ldots,10^{-30}$ and exact zero. Realized FP32 L2/RMS and $q=r/\sqrt{d\epsilon}$ are stored separately from requested values. At zero the two directions produce the same input: CE, logit hashes, input-gradient summaries and layer records match exactly. Thus 104 raw scan records per checkpoint represent 100 distinct design inputs after excluding the four duplicate zero-direction records. Table~\ref{tab:rmm_primary} gives all 16 cases at the native and fixed extreme radii; no example is selected for a favorable response in any checkpoint, and all four cases enter every summary.

\begin{table*}[!t]\centering\small
\setlength{\tabcolsep}{4pt}
\begin{tabular*}{\linewidth}{@{\extracolsep{\fill}}lcccccc@{}}
\toprule
Model & Case & $r_{\rm native}$ & $G_{\rm native}$ & $G_{10^{-30}}$ & Amplification & CE native/tiny\\\midrule
H27 & VQA & 107 & 0.05757 & $4.1\!\times\!10^{13}$ & $7.12\!\times\!10^{14}$ & 20.8039/16.6298\\
H27 & TextVQA & 145.8 & 0.01681 & $3.76\!\times\!10^{12}$ & $2.24\!\times\!10^{14}$ & 5.9313/6.2274\\
H27 & ChartQA & 54.19 & 0.005512 & $1.51\!\times\!10^{12}$ & $2.75\!\times\!10^{14}$ & 5.4020/5.4426\\
H27 & Caption & 108 & 0.002214 & $1.63\!\times\!10^{11}$ & $7.34\!\times\!10^{13}$ & 4.1186/4.0921\\
H4 & VQA & 11.94 & 0.1565 & $3.95\!\times\!10^{11}$ & $2.53\!\times\!10^{12}$ & 16.2181/15.3586\\
H4 & TextVQA & 11.33 & 0.4301 & $3.58\!\times\!10^{11}$ & $8.32\!\times\!10^{11}$ & 2.0739/2.3692\\
H4 & ChartQA & 11.03 & 0.03868 & $9.26\!\times\!10^{10}$ & $2.39\!\times\!10^{12}$ & 3.5618/3.5866\\
H4 & Caption & 12.59 & 0.01189 & $6.11\!\times\!10^{10}$ & $5.13\!\times\!10^{12}$ & 4.9316/4.8735\\
A2 & VQA & 26.38 & 0.2392 & 4977 & $2.08\!\times\!10^{4}$ & 31.0903/31.1122\\
A2 & TextVQA & 23.37 & 0.03437 & 4745 & $1.38\!\times\!10^{5}$ & 12.1829/12.1833\\
A2 & ChartQA & 46.04 & 0.02757 & 2123 & $7.7\!\times\!10^{4}$ & 3.0862/3.0129\\
A2 & Caption & 21.63 & 0.004376 & 712.1 & $1.63\!\times\!10^{5}$ & 5.1504/5.1601\\
A3 & VQA & 130.8 & 0.002796 & 971.5 & $3.47\!\times\!10^{5}$ & 10.7219/10.6234\\
A3 & TextVQA & 57.88 & 0.00461 & 211 & $4.58\!\times\!10^{4}$ & 6.4930/6.4965\\
A3 & ChartQA & 94.54 & 0.004084 & 78.33 & $1.92\!\times\!10^{4}$ & 2.3089/2.4608\\
A3 & Caption & 106.9 & 0.001353 & 90.47 & $6.69\!\times\!10^{4}$ & 3.3628/3.3465\\
\bottomrule\end{tabular*}
\caption{All fixed primary-direction probes, $G=\|\nabla_{x_t}L\|_\infty$. Amplification divides the extreme input VJP by the same-case native-magnitude input VJP. The extreme radius is $10^{-30}$ before the recorded FP32 cast; actual realized radii are retained in the CSV. Each checkpoint contributes four distinct conditions.}\label{tab:rmm_primary}
\end{table*}

Both attention models (A2, A3) also amplify sensitivity, as in Table~\ref{tab:crossmodel_summary}. The difference is the observed scale of the response. At the fixed extreme radius, H27 reaches $1.63\times10^{11}$--$4.10\times10^{13}$ and H4 $6.11\times10^{10}$--$3.95\times10^{11}$, versus 712--4977 for A2 and 78--972 for A3. Because sizes, training histories, templates and visual side paths also differ across checkpoints, the within-checkpoint interventions below test the selected GDN route directly.

\section{Complete preactivation factorial}\label{app:rmm_gate}
For each hybrid and each fixed probe, the first GDN preactivation is patched at its actual \texttt{in\_proj\_z} output, before SiLU, only at the selected visual token. The donor $z_c$ is captured from the \emph{same checkpoint and example at native visual magnitude}. At fixed extreme input $r=10^{-30}$, define stop-gradient $\operatorname{sg}$ and cross original/restored values with keep/cut patch Jacobians as follows:
\begin{equation}
\begin{aligned}
 z_{O,K}&=z,&z_{O,C}&=\operatorname{sg}(z),\\
 z_{R,K}&=z+\operatorname{sg}(z_c-z),&z_{R,C}&=\operatorname{sg}\!\left(z+\operatorname{sg}(z_c-z)\right).
\end{aligned}\label{eq:rmm_st}
\end{equation}
The patch Jacobian with respect to $z$ is I for keep and 0 for cut. The implementation uses a custom autograd operator~\cite{pytorch} with an exact donor-valued forward and identity/zero backward (a straight-through construction~\cite{ste}), rather than evaluating a potentially cancellation-sensitive FP32 subtraction/addition in the schematic expression. SiLU and all subsequent operations are evaluated at the \emph{effective new forward value}; Eq.~\eqref{eq:rmm_st} does not preserve their original numerical derivatives. The historical $y$ path and all other token positions stay in the model graph. Exact patch dispatch, donor shape/dtype/device and donor-value equality are recorded. Keep/cut pairs have identical forward logits and CE. No GDN factorial is fabricated for A2/A3.

\begin{figure}[!htb]
\centering
\includegraphics[width=.49\linewidth]{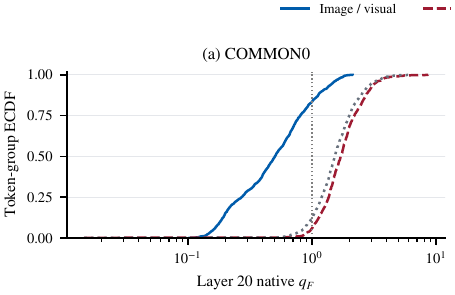}\hfill
\includegraphics[width=.49\linewidth]{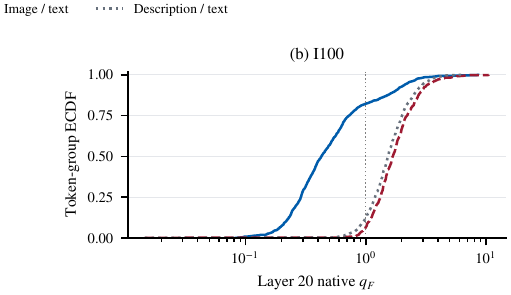}
\caption{\textbf{Complete layer-20 fixed-cohort distributions.} The parent state COMMON0 (left) and the image-trained state I100 (right), with every image-visual, same-image conditioning-text and description-text token$\times$1024D-group observation. The native $q_F$ measures internal pre-normalization scale.}\label{fig:nig2depth}
\end{figure}

Tables~\ref{tab:rmm_gate27}--\ref{tab:rmm_gate4} retain all 32 cells. Only cutting the selected derivative lowers sensitivity but leaves input VJPs around $10^8$--$10^{10}$. Restoring the gate preactivation lowers it further, despite keeping the patch Jacobian. Thus the forward readout matters beyond this selected derivative cut. This same-input test localizes the effect to the forward gate value at the selected token. Loss and sensitivity have different signs, since all four H27 restored CEs decrease whereas H4 TextVQA CE increases by 0.233995 despite the strong sensitivity reduction, which separates the two outcomes.

\begin{table*}[!t]\centering\small
\setlength{\tabcolsep}{4pt}
\begin{tabular*}{\linewidth}{@{\extracolsep{\fill}}lccccc@{}}
\toprule
Case & Value/derivative & $\|\nabla L\|_\infty$ & $\|\nabla L\|_{2,64}$ & CE & First floor-crossing\\\midrule
VQA & O/K & $4.102\!\times\!10^{13}$ & $7.796\!\times\!10^{14}$ & 16.629833 & 3\\
VQA & O/C & $4.418\!\times\!10^{10}$ & $3.187\!\times\!10^{11}$ & 16.629833 & 3\\
VQA & R/K & 34.747 & 384.63 & 14.416868 & 0\\
VQA & R/C & 15.621 & 140.05 & 14.416868 & 0\\
TextVQA & O/K & $3.765\!\times\!10^{12}$ & $7.171\!\times\!10^{13}$ & 6.227369 & 3\\
TextVQA & O/C & $3.892\!\times\!10^{9}$ & $2.782\!\times\!10^{10}$ & 6.227369 & 3\\
TextVQA & R/K & 1.835 & 31.744 & 6.125816 & 0\\
TextVQA & R/C & 0.78303 & 13.332 & 6.125816 & 0\\
ChartQA & O/K & $1.514\!\times\!10^{12}$ & $2.871\!\times\!10^{13}$ & 5.442643 & 3\\
ChartQA & O/C & $1.541\!\times\!10^{9}$ & $1.128\!\times\!10^{10}$ & 5.442643 & 3\\
ChartQA & R/K & 1.4304 & 23.791 & 5.304264 & 0\\
ChartQA & R/C & 1.0307 & 16.358 & 5.304264 & 0\\
Caption & O/K & $1.626\!\times\!10^{11}$ & $3.042\!\times\!10^{12}$ & 4.092113 & 3\\
Caption & O/C & $1.934\!\times\!10^{8}$ & $1.505\!\times\!10^{9}$ & 4.092113 & 3\\
Caption & R/K & 0.96729 & 12.737 & 4.062777 & 0\\
Caption & R/C & 0.58048 & 10.134 & 4.062777 & 0\\
\bottomrule\end{tabular*}
\caption{Complete H27 four-cell preactivation factorial at $r=10^{-30}$. O/R mean original/restored value, K/C keep/cut the patch derivative. FP64 denotes norm accumulation. Floor-crossing is zero-based residual-output RMS $\ge\sqrt{\epsilon}=10^{-3}$, not an accuracy or semantic threshold. Layer 3 is the \emph{fourth} decoder block and the first attention block in each hybrid; layer 0 is the first block.}\label{tab:rmm_gate27}
\end{table*}

\begin{table*}[!t]\centering\small
\setlength{\tabcolsep}{4pt}
\begin{tabular*}{\linewidth}{@{\extracolsep{\fill}}lccccc@{}}
\toprule
Case & Value/derivative & $\|\nabla L\|_\infty$ & $\|\nabla L\|_{2,64}$ & CE & First floor-crossing\\\midrule
VQA & O/K & $3.953\!\times\!10^{11}$ & $1.301\!\times\!10^{12}$ & 15.358603 & 3\\
VQA & O/C & $4.79\!\times\!10^{8}$ & $1.707\!\times\!10^{9}$ & 15.358603 & 3\\
VQA & R/K & 194.68 & 1036.6 & 14.764814 & 0\\
VQA & R/C & 85.591 & 664.31 & 14.764814 & 0\\
TextVQA & O/K & $3.579\!\times\!10^{11}$ & $1.179\!\times\!10^{12}$ & 2.369230 & 3\\
TextVQA & O/C & $5.822\!\times\!10^{8}$ & $1.751\!\times\!10^{9}$ & 2.369230 & 3\\
TextVQA & R/K & 59.32 & 330.73 & 2.603224 & 0\\
TextVQA & R/C & 39.374 & 268.28 & 2.603224 & 0\\
ChartQA & O/K & $9.259\!\times\!10^{10}$ & $3.051\!\times\!10^{11}$ & 3.586564 & 3\\
ChartQA & O/C & $1.183\!\times\!10^{8}$ & $3.887\!\times\!10^{8}$ & 3.586564 & 3\\
ChartQA & R/K & 16.258 & 127.55 & 3.419405 & 0\\
ChartQA & R/C & 18.581 & 89.541 & 3.419405 & 0\\
Caption & O/K & $6.106\!\times\!10^{10}$ & $2.01\!\times\!10^{11}$ & 4.873514 & 3\\
Caption & O/C & $9.901\!\times\!10^{7}$ & $3.083\!\times\!10^{8}$ & 4.873514 & 3\\
Caption & R/K & 10.644 & 60.818 & 4.825229 & 0\\
Caption & R/C & 6.0225 & 35.258 & 4.825229 & 0\\
\bottomrule\end{tabular*}
\caption{Complete H4 four-cell preactivation factorial at $r=10^{-30}$. O/R mean original/restored value, K/C keep/cut the patch derivative. FP64 denotes norm accumulation. Floor-crossing is zero-based residual-output RMS $\ge\sqrt{\epsilon}=10^{-3}$, not an accuracy or semantic threshold. Layer 3 is the \emph{fourth} decoder block and the first attention block in each hybrid; layer 0 is the first block.}\label{tab:rmm_gate4}
\end{table*}

\section{Trajectories and zero controls}\label{app:rmm_depth}
We define residual scale recovery descriptively as the first measured residual-output RMS at least $\sqrt{\epsilon}=10^{-3}$. At the extreme input, all eight hybrid examples first cross at zero-based layer 3, and restoration moves the crossing to layer 0. Their unpatched early residuals are tiny but \emph{not exactly zero}; the first nonzero index remains 0. All eight attention examples cross at layer 0. Table~\ref{tab:rmm_recovery} includes the early residual magnitude for each case. Within a checkpoint, the selected visual slot has the same preceding prefix across these four cases. Causal access to that shared prefix explains almost identical first-block responses in the attention controls; each checkpoint thus provides a consistent four-case view.

\begin{table*}[!t]\centering\small
\setlength{\tabcolsep}{4pt}
\begin{tabular*}{\linewidth}{@{\extracolsep{\fill}}lccccc@{}}
\toprule
Model & Case & Original block 0 RMS & First crossing & Restored block 0 RMS & First crossing\\\midrule
H27 & VQA & $1.124\!\times\!10^{-28}$ & 3 & 0.35163 & 0\\
H27 & TextVQA & $1.377\!\times\!10^{-28}$ & 3 & 0.35592 & 0\\
H27 & ChartQA & $1.126\!\times\!10^{-28}$ & 3 & 0.30515 & 0\\
H27 & Caption & $9.213\!\times\!10^{-29}$ & 3 & 0.42136 & 0\\
H4 & VQA & $7.743\!\times\!10^{-30}$ & 3 & 0.034477 & 0\\
H4 & TextVQA & $1.233\!\times\!10^{-29}$ & 3 & 0.04646 & 0\\
H4 & ChartQA & $9.301\!\times\!10^{-30}$ & 3 & 0.040594 & 0\\
H4 & Caption & $8.569\!\times\!10^{-30}$ & 3 & 0.034102 & 0\\
A2 & VQA & 0.31575 & 0 & -- & --\\
A2 & TextVQA & 0.31575 & 0 & -- & --\\
A2 & ChartQA & 0.31575 & 0 & -- & --\\
A2 & Caption & 0.31575 & 0 & -- & --\\
A3 & VQA & 0.2818 & 0 & -- & --\\
A3 & TextVQA & 0.2818 & 0 & -- & --\\
A3 & ChartQA & 0.2818 & 0 & -- & --\\
A3 & Caption & 0.2818 & 0 & -- & --\\
\bottomrule\end{tabular*}
\caption{All 16 extreme-input cases and all eight restored-keep conditions (24 trajectories summarized). Original/restored comparisons use the same input and checkpoint; restored entries do not apply to the attention controls, which have no GDN gate to restore. Crossing uses $10^{-3}$ and zero-based indexing. Full raw layer trajectories are retained in the archive.}\label{tab:rmm_recovery}
\end{table*}

\begin{figure}[!htb]\centering
\includegraphics[width=\linewidth]{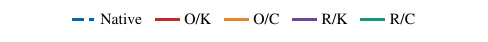}\\[1pt]
\includegraphics[width=.49\linewidth]{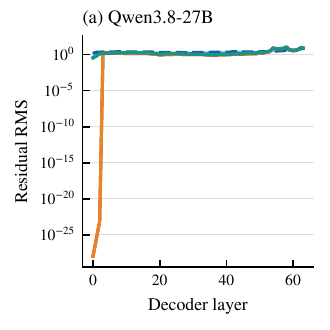}\hfill
\includegraphics[width=.49\linewidth]{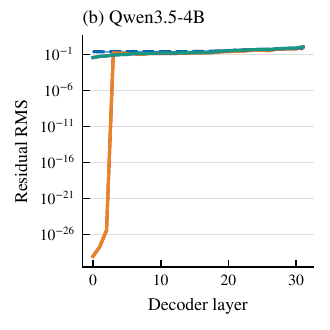}
\caption{\textbf{Complete hybrid decoder-depth residual trajectories.} All four preactivation arms and the native-magnitude reference for the four fixed probes; thin curves are cases and thick curves all-probe medians. The complete 64 and 32 block traces extend the early mechanism window of the main text.}\label{fig:rmm_depthsupp}
\end{figure}

\begin{figure}[!htb]\centering
\includegraphics[width=.49\linewidth]{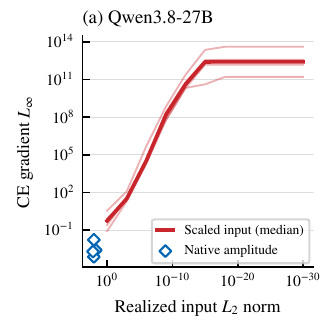}\hfill
\includegraphics[width=.49\linewidth]{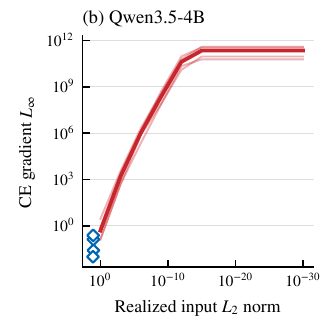}\\[2pt]
\includegraphics[width=.49\linewidth]{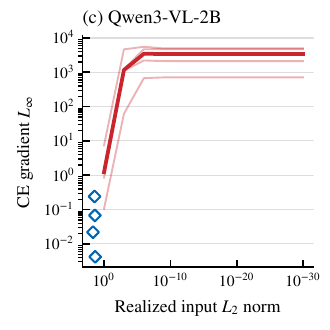}\hfill
\includegraphics[width=.49\linewidth]{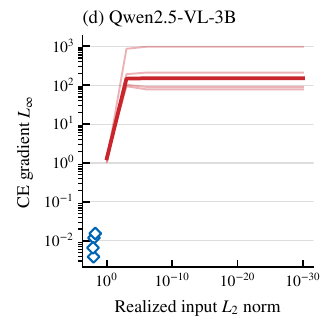}
\caption{\textbf{Same-position prompt-text direction control.} An ordinary prompt-token direction is installed at the same visual slot for the four fixed cases; thin curves are cases and thick curves their medians at every measured positive radius. Blue diamonds give the control at native visual magnitude.}\label{fig:rmm_textsupp}
\end{figure}

The panels below extend the early mechanism window of the main text to the complete decoder depth (Figure~\ref{fig:rmm_depthsupp}), and repeat the scan with a same-position lexical direction so that direction is controlled while position and context are held fixed (Figure~\ref{fig:rmm_textsupp}) for all four fixed cases.

% one row, two columns: the two hybrid trajectories side by side (legend sits above the left panel)

% four checkpoints as a 2 x 2 grid inside one column

Driving the same slot to exact zero erases direction, so the visual and lexical zero controls coincide exactly, reporting identical CE, logit hashes, input-gradient summaries and layer records for both direction labels.

\begin{figure}[!htb]\centering
\includegraphics[width=\linewidth]{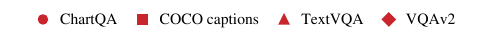}\\[1pt]
\includegraphics[width=.49\linewidth]{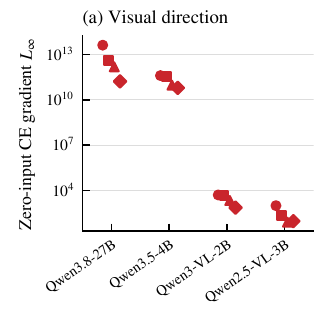}\hfill
\includegraphics[width=.49\linewidth]{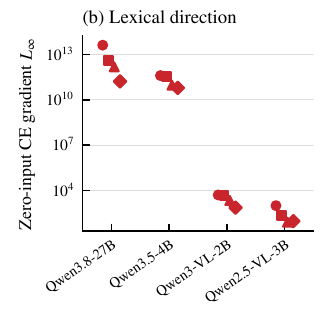}
\caption{\textbf{Exact-zero controls at the first visual slot.} All four fixed cases per checkpoint for (a) the visual direction and (b) the same-position lexical direction. Because zero erases direction, the two panels coincide in CE, logit hashes, gradient summaries and layer records.}\label{fig:rmm_zerovisualsupp}\label{fig:rmm_zerotextsupp}
\end{figure}

\section{Natural amplitude denominators}\label{app:rmm_natural}
The natural census precedes every artificial replacement. External visual tokens are measured \emph{after} image-placeholder substitution by the native visual encoder/merger. Ordinary prompt text and retained special markers form two other cohorts; the answer suffix is excluded. Their recorded position sets partition the complete prompt prefix without overlap. A visible image-placeholder ID is therefore not counted as an unmodified word-embedding row. The reference $q=\operatorname{RMS}(x)/\sqrt{\epsilon}$ uses the actual first decoder epsilon. The thresholds $q\le0.1$, $q\le1$ and exact zero are recorded as separate observations for every cohort.

\begin{figure}[!htb]
\centering\includegraphics[width=\linewidth]{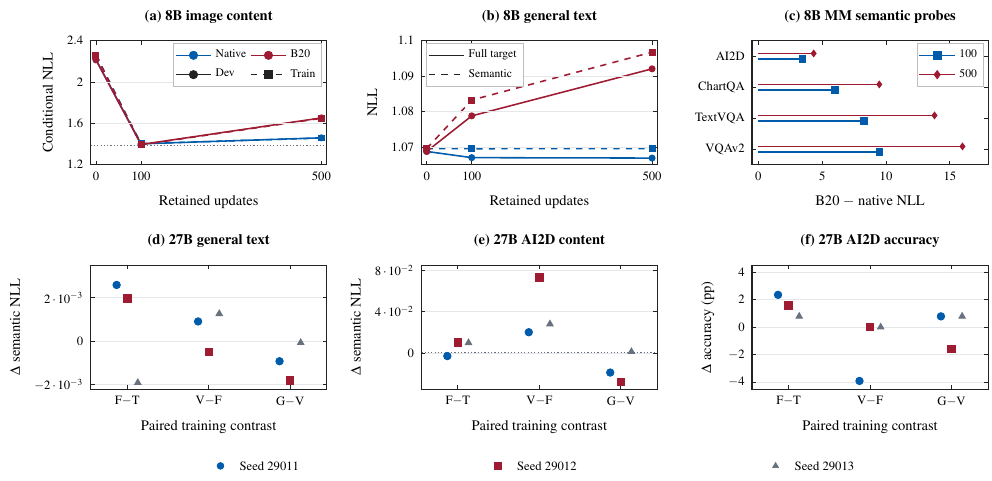}
\caption{\textbf{Retained adaptation gives task-dependent semantic outcomes.} Endpoints of the native 27B decoder-LoRA comparison. Arm A trains on text only, B adds the image--question--answer objective, and C runs the multimodal pass but discards its gradient. The per-task signs disagree.}\label{fig:native_retained_semantic}
\end{figure}

Every threshold count in Tables~\ref{tab:rmm_natural_all}--\ref{tab:rmm_natural_domains} is zero. Each model has 0/128 images containing an external token with $q\le1$, in every reported cohort; each domain has 0/32. The visual minima are 193.919,22.289,178.831 and 236.481 for H27/H4/A2/A3. The panel thus quantifies how far each released interface sits from the floor. Explanations based on unused lookup rows in text models~\cite{nearzero} do not carry over to a shared visual projector, which has neither an unused row nor an output-vocabulary counterpart for the image tokens.

\begin{table*}[!t]\centering\small
\setlength{\tabcolsep}{4pt}
\begin{tabular*}{\linewidth}{@{\extracolsep{\fill}}lcccccccc@{}}
\toprule
Model & Cohort & Images & Tokens & Min $q$ & Median $q$ & $q\le.1$ & $q\le1$ & Zero\\\midrule
H27 & Visual & 128 & 30033 & 193.92 & 863.53 & 0 & 0 & 0\\
H27 & Prompt text & 128 & 2548 & 10.22 & 12.73 & 0 & 0 & 0\\
H27 & Special & 128 & 384 & 11.721 & 13.821 & 0 & 0 & 0\\
H4 & Visual & 128 & 30033 & 22.289 & 150.72 & 0 & 0 & 0\\
H4 & Prompt text & 128 & 2548 & 9.6793 & 12.952 & 0 & 0 & 0\\
H4 & Special & 128 & 384 & 9.4048 & 9.621 & 0 & 0 & 0\\
A2 & Visual & 128 & 30033 & 178.83 & 432 & 0 & 0 & 0\\
A2 & Prompt text & 128 & 1780 & 24.148 & 31.265 & 0 & 0 & 0\\
A2 & Special & 128 & 640 & 12.68 & 12.74 & 0 & 0 & 0\\
A3 & Visual & 128 & 30501 & 236.48 & 1411.4 & 0 & 0 & 0\\
A3 & Prompt text & 128 & 2932 & 13.326 & 19.207 & 0 & 0 & 0\\
A3 & Special & 128 & 896 & 13.834 & 13.87 & 0 & 0 & 0\\
\bottomrule\end{tabular*}
\caption{Natural external cohorts, pooled only within each specified checkpoint/cohort. The last three columns are token counts; image-level event counts are also zero.}\label{tab:rmm_natural_all}
\end{table*}

\begin{table}[!htb]\centering\footnotesize
\setlength{\tabcolsep}{3pt}
\begin{tabular*}{\linewidth}{@{\extracolsep{\fill}}lccccccc@{}}
\toprule
Model & Domain & $n_V$ & $n_T$ & $n_S$ & Min $q_V$ & Min $q_T$ & Min $q_S$\\\midrule
H27 & VQA & 7727 & 582 & 96 & 193.92 & 11.724 & 11.721\\
H27 & TextVQA & 7718 & 643 & 96 & 212.1 & 10.22 & 11.721\\
H27 & ChartQA & 7007 & 843 & 96 & 208.35 & 10.22 & 11.721\\
H27 & Caption & 7581 & 480 & 96 & 213.91 & 10.22 & 11.721\\
H4 & VQA & 7727 & 582 & 96 & 26.832 & 9.6793 & 9.4048\\
H4 & TextVQA & 7718 & 643 & 96 & 23.231 & 9.8258 & 9.4048\\
H4 & ChartQA & 7007 & 843 & 96 & 22.289 & 9.9091 & 9.4048\\
H4 & Caption & 7581 & 480 & 96 & 25.456 & 10.636 & 9.4048\\
A2 & VQA & 7727 & 390 & 160 & 183.74 & 25.334 & 12.68\\
A2 & TextVQA & 7718 & 451 & 160 & 180.23 & 25.334 & 12.68\\
A2 & ChartQA & 7007 & 651 & 160 & 178.83 & 24.148 & 12.68\\
A2 & Caption & 7581 & 288 & 160 & 186.95 & 25.334 & 12.68\\
A3 & VQA & 7759 & 678 & 224 & 289.84 & 13.326 & 13.834\\
A3 & TextVQA & 7718 & 739 & 224 & 258.68 & 13.979 & 13.834\\
A3 & ChartQA & 7267 & 939 & 224 & 236.48 & 13.759 & 13.834\\
A3 & Caption & 7757 & 576 & 224 & 319.23 & 15.267 & 13.834\\
\bottomrule\end{tabular*}
\caption{All domain-level natural denominators and minima; each row contains 32 images. V/T/S denote visual, ordinary prompt text and retained special markers. For \emph{every} model/domain/cohort, all three token counts $q\le0.1$, $q\le1$ and exact-zero equal 0; the corresponding image-event counts equal 0/32. Every domain is reported.}\label{tab:rmm_natural_domains}
\end{table}

For H27/H4 the census also records first-GDN historical readout $y$, gate preactivation, SiLU activation, normalized $y$, the \emph{actual} gated product $N_\epsilon(y)\odot\operatorname{SiLU}(z)$ and actual output. These visual-token/head summaries retain their own head counts and 128-dimensional normalization domains; they are not pooled with external-token event rates. In this norm-before-gate implementation, $y\odot\operatorname{SiLU}(z)$ is not a measured pre-normalization node. Exact reconstruction of the actual output is checked. Attention checkpoints have no corresponding GDN node and are labelled not applicable.

\section{What this replication establishes}\label{app:rmm_limits}
Across these released VLMs, artificial single-slot scale reduction exposes heterogeneous CE-input sensitivity. Within both tested GDN checkpoints, the same-example preactivation factorial identifies a gate-dependent delay in forward residual recovery, where restoration is more effective than cutting one local derivative. The same readout algebra applies to any gated decoder whose current-token gate can close, and the expanded comparison confirms it across four different readout operator types in released models.

The 128-image diagnostic panel measures the natural margin of each interface above the floor. All tested input gradients and their FP32 norm reductions are finite, and same-position text controls place the effect in the position and its readout. The 8B and 27B learning studies in the archive add training-side evidence for the same route.

% ---------------------------------------------------------------------------
% Wiring: appendix_legacy.tex and appendix_cvpr_discussion.tex are intentionally
% NOT \input here. The full historical retained-training archive would push the
% document well past the 30-page supplement cap; the compiled supplement keeps
% the cross-model phenomenon, mechanism, gradient-route and boundary material.

% Curated mechanism/route figure supplement (selected from the historical archive,
% organized to follow the main line: phenomenon -> readout mechanism -> gradient route -> boundaries).
% The figure floats themselves are inserted into the expanded supplement (appendix_expanded.tex)
% so that they interleave with running text; this file keeps the narrative that walks through them. Multi-panel source
% figures are split into their panels (figures/panels/, see README_splitpanels.py) so
% that every panel can be placed at a legible width.
\section{Mechanism and gradient-route figures}\label{app:mechanism_figures}
This supplement collects the released-model and controlled-probe visualizations that most directly support the main-line mechanism; the full historical control set (retained-learning and text-capability panels) accompanies the archive.

\subsection{Faint inputs and update allocation}
Two observations frame the rest of the supplement. First, the delayed residual recovery reported in the main text is a property of the faint-input regime alone, since the same checkpoints are at normal scale from block~0 under their native inputs, and no natural image in the fixed panel reaches that regime at all, as Figure~\ref{fig:recovery} shows. Second, a finite visual gradient still matters for where an update goes, since Figure~\ref{fig:fv0} shows that it changes how a shared clipping budget is divided among the parameter groups.

\subsection{First-readout value and Jacobians}
The readout decomposes into the gated product $u_F=y\operatorname{SiLU}(z)$ and its normalization $R_F$. Figure~\ref{fig:nig0function} separates the functional effect of a changed training view from the internal scale of that product, and Figure~\ref{fig:nig0layers} shows that a small gated product coexists with a nonzero normalized readout. Normalization then reverses the apparent visual/text scale ordering, and restoring residual scale need not improve CE (Figure~\ref{fig:scaleorder}). Figures~\ref{fig:nig2depth} and~\ref{fig:nig2depthsummaries} give the complete fixed-cohort depth distributions behind the preselected summaries.

\subsection{Clipping mediation and coupling}
The route from a readout cotangent to a parameter update passes through global clipping, which couples parameter groups that have no direct gradient relation. Figure~\ref{fig:nig1} localizes that mediation by replaying a fixed coefficient. Figure~\ref{fig:paths} then shows that adding a gradient path changes a shared budget, Figure~\ref{fig:prediction} that a posthoc coefficient prediction retains a substantial vector error, and Figure~\ref{fig:warm} that total Adam movement can conceal a lost current batch. Figure~\ref{fig:c58} closes the section with a fixed-cotangent contrast.

\subsection{Target and training boundaries}
Three controls sharpen the claim. Target and association choices change the same local update, so an image-question-answer objective cannot be equated with its image information (Figure~\ref{fig:targets}). Changed upstream gradients do not imply uniform functional gains (Figure~\ref{fig:nig2function}). Finally, the retained adaptation endpoints disagree in sign across tasks, so neither larger joint gradients nor more frequent clipping implies a uniform text cost (Figure~\ref{fig:native_retained_semantic}).

% Caption macro that reuses the class caption format without the caption package.
\makeatletter
\newcommand{\recordcaption}[1]{\par\refstepcounter{table}\@makecaption{\tablename~\thetable}{#1}\par\vspace{2pt}}
\makeatother
\renewcommand{\arraystretch}{0.93}
% Record tables flow with the columns; pending figure floats of the preceding section interleave with them.

% Complete numerical tables in the two-column format: each record table is split into fixed-size
% chunks that flow with the columns; the first chunk carries the caption, later chunks a 'continued' line.
\section{Complete numerical tables}\label{app:longtables}
The four complete record tables are collected here so that the preceding supplement stays in the two-column format of the main text. Captions and labels are unchanged, and every row of the original records is retained; long tables continue across column chunks, and every case name drops the uniform \texttt{\_000} probe index that all rows share.

\noindent\begin{minipage}{\linewidth}\centering\scriptsize\setlength{\tabcolsep}{2pt}
\recordcaption{Native and extreme-input endpoints, all four fixed cases and both same-position directions. V/T denote visual and lexical directions at the visual slot.}\label{tab:expanded_endpoints}
\begin{tabular*}{\linewidth}{@{\extracolsep{\fill}}lcccccc@{}}\toprule
Checkpoint & Case & Dir. & Radius & CE & VJP $L_\infty$ & $L_2$ (FP64)\\\midrule
q38-27b & vqav2 & V & native & 20.804 & 0.05757 & 1.0074\\
q38-27b & vqav2 & V & 1e-30 & 16.63 & 4.1018e+13 & 7.7962e+14\\
q38-27b & vqav2 & T & native & 16.253 & 0.016948 & 0.22174\\
q38-27b & vqav2 & T & 1e-30 & 16.63 & 4.1018e+13 & 7.7963e+14\\
q38-27b & textvqa & V & native & 5.9313 & 0.016807 & 0.32743\\
q38-27b & textvqa & V & 1e-30 & 6.2274 & 3.7647e+12 & 7.1712e+13\\
q38-27b & textvqa & T & native & 6.1478 & 0.0019353 & 0.036727\\
q38-27b & textvqa & T & 1e-30 & 6.2274 & 3.7647e+12 & 7.1712e+13\\
q38-27b & chartqa & V & native & 5.402 & 0.0055115 & 0.10961\\
q38-27b & chartqa & V & 1e-30 & 5.4426 & 1.5138e+12 & 2.8706e+13\\
q38-27b & chartqa & T & native & 5.3962 & 0.0025119 & 0.039213\\
q38-27b & chartqa & T & 1e-30 & 5.4426 & 1.5135e+12 & 2.8701e+13\\
q38-27b & coco\_captions & V & native & 4.1186 & 0.0022142 & 0.048022\\
q38-27b & coco\_captions & V & 1e-30 & 4.0921 & 1.6257e+11 & 3.0424e+12\\
q38-27b & coco\_captions & T & native & 4.094 & 0.00074336 & 0.015604\\
q38-27b & coco\_captions & T & 1e-30 & 4.0921 & 1.6254e+11 & 3.0419e+12\\
q35-4b & vqav2 & V & native & 16.218 & 0.15646 & 2.151\\
q35-4b & vqav2 & V & 1e-30 & 15.359 & 3.9534e+11 & 1.3014e+12\\
q35-4b & vqav2 & T & native & 16.335 & 0.23682 & 2.0428\\
q35-4b & vqav2 & T & 1e-30 & 15.359 & 3.9534e+11 & 1.3014e+12\\
q35-4b & textvqa & V & native & 2.0739 & 0.43009 & 4.572\\
q35-4b & textvqa & V & 1e-30 & 2.3692 & 3.5791e+11 & 1.1788e+12\\
q35-4b & textvqa & T & native & 2.7002 & 0.13155 & 1.0675\\
q35-4b & textvqa & T & 1e-30 & 2.3692 & 3.5792e+11 & 1.1788e+12\\
q35-4b & chartqa & V & native & 3.5618 & 0.038682 & 0.42759\\
q35-4b & chartqa & V & 1e-30 & 3.5866 & 9.2588e+10 & 3.0509e+11\\
q35-4b & chartqa & T & native & 3.6612 & 0.025618 & 0.29683\\
q35-4b & chartqa & T & 1e-30 & 3.5866 & 9.2589e+10 & 3.0509e+11\\
q35-4b & coco\_captions & V & native & 4.9316 & 0.011892 & 0.15575\\
q35-4b & coco\_captions & V & 1e-30 & 4.8735 & 6.1058e+10 & 2.0101e+11\\
\bottomrule\end{tabular*}
\end{minipage}\vspace{6pt}

\begin{center}\scriptsize\setlength{\tabcolsep}{2pt}
\begin{tabular*}{\linewidth}{@{\extracolsep{\fill}}lcccccc@{}}\toprule
\multicolumn{7}{l}{\emph{Table~\ref{tab:expanded_endpoints}, continued (2/6)}}\\\midrule
Checkpoint & Case & Dir. & Radius & CE & VJP $L_\infty$ & $L_2$ (FP64)\\\midrule
q35-4b & coco\_captions & T & native & 4.7994 & 0.0098024 & 0.11604\\
q35-4b & coco\_captions & T & 1e-30 & 4.8735 & 6.1058e+10 & 2.0101e+11\\
q3vl-2b & vqav2 & V & native & 31.09 & 0.23917 & 0.6408\\
q3vl-2b & vqav2 & V & 1e-30 & 31.112 & 4976.6 & 19221\\
q3vl-2b & vqav2 & T & native & 31.44 & 0.2406 & 0.87892\\
q3vl-2b & vqav2 & T & 1e-30 & 31.112 & 4976.6 & 19221\\
q3vl-2b & textvqa & V & native & 12.183 & 0.034372 & 0.12086\\
q3vl-2b & textvqa & V & 1e-30 & 12.183 & 4745.2 & 10083\\
q3vl-2b & textvqa & T & native & 12.043 & 0.067772 & 0.22079\\
q3vl-2b & textvqa & T & 1e-30 & 12.183 & 4745.2 & 10083\\
q3vl-2b & chartqa & V & native & 3.0862 & 0.027567 & 0.1447\\
q3vl-2b & chartqa & V & 1e-30 & 3.0129 & 2123.4 & 5837.7\\
q3vl-2b & chartqa & T & native & 3.1048 & 0.022004 & 0.13131\\
q3vl-2b & chartqa & T & 1e-30 & 3.0129 & 2123.4 & 5837.7\\
q3vl-2b & coco\_captions & V & native & 5.1504 & 0.0043762 & 0.014155\\
q3vl-2b & coco\_captions & V & 1e-30 & 5.1601 & 712.08 & 1395.5\\
q3vl-2b & coco\_captions & T & native & 5.1713 & 0.0042081 & 0.019694\\
q3vl-2b & coco\_captions & T & 1e-30 & 5.1601 & 712.08 & 1395.5\\
q25vl-3b & vqav2 & V & native & 10.722 & 0.0027959 & 0.031649\\
q25vl-3b & vqav2 & V & 1e-30 & 10.623 & 971.52 & 1668\\
q25vl-3b & vqav2 & T & native & 10.548 & 0.0065825 & 0.028898\\
q25vl-3b & vqav2 & T & 1e-30 & 10.623 & 971.52 & 1668\\
q25vl-3b & textvqa & V & native & 6.493 & 0.0046103 & 0.052783\\
q25vl-3b & textvqa & V & 1e-30 & 6.4965 & 210.97 & 366.8\\
q25vl-3b & textvqa & T & native & 6.4952 & 0.01539 & 0.055289\\
q25vl-3b & textvqa & T & 1e-30 & 6.4965 & 210.97 & 366.8\\
q25vl-3b & chartqa & V & native & 2.3089 & 0.0040836 & 0.027386\\
q25vl-3b & chartqa & V & 1e-30 & 2.4608 & 78.327 & 192.97\\
q25vl-3b & chartqa & T & native & 2.3279 & 0.011864 & 0.040375\\
q25vl-3b & chartqa & T & 1e-30 & 2.4608 & 78.327 & 192.97\\
\bottomrule\end{tabular*}
\end{center}

\begin{center}\scriptsize\setlength{\tabcolsep}{2pt}
\begin{tabular*}{\linewidth}{@{\extracolsep{\fill}}lcccccc@{}}\toprule
\multicolumn{7}{l}{\emph{Table~\ref{tab:expanded_endpoints}, continued (3/6)}}\\\midrule
Checkpoint & Case & Dir. & Radius & CE & VJP $L_\infty$ & $L_2$ (FP64)\\\midrule
q25vl-3b & coco\_captions & V & native & 3.3628 & 0.0013527 & 0.016053\\
q25vl-3b & coco\_captions & V & 1e-30 & 3.3465 & 90.474 & 188.39\\
q25vl-3b & coco\_captions & T & native & 3.3466 & 0.0038713 & 0.011114\\
q25vl-3b & coco\_captions & T & 1e-30 & 3.3465 & 90.474 & 188.39\\
qwen38-flash-next & vqav2 & V & native & 15.314 & 1.0201 & 12.503\\
qwen38-flash-next & vqav2 & V & 1e-30 & 11.496 & 436.05 & 1450.7\\
qwen38-flash-next & vqav2 & T & native & 12.701 & 2.418 & 22.685\\
qwen38-flash-next & vqav2 & T & 1e-30 & 11.496 & 436.05 & 1450.7\\
qwen38-flash-next & textvqa & V & native & 3.5343 & 0.57692 & 4.999\\
qwen38-flash-next & textvqa & V & 1e-30 & 3.7424 & 57.31 & 198.05\\
qwen38-flash-next & textvqa & T & native & 3.5253 & 0.37844 & 4.8248\\
qwen38-flash-next & textvqa & T & 1e-30 & 3.7424 & 57.309 & 198.04\\
qwen38-flash-next & chartqa & V & native & 4.2921 & 0.35169 & 3.7407\\
qwen38-flash-next & chartqa & V & 1e-30 & 4.5871 & 34.187 & 71.377\\
qwen38-flash-next & chartqa & T & native & 4.627 & 0.65631 & 3.8917\\
qwen38-flash-next & chartqa & T & 1e-30 & 4.5871 & 34.187 & 71.378\\
qwen38-flash-next & coco\_captions & V & native & 4.3517 & 0.097144 & 1.2658\\
qwen38-flash-next & coco\_captions & V & 1e-30 & 4.624 & 16.103 & 55.517\\
qwen38-flash-next & coco\_captions & T & native & 4.6576 & 0.29267 & 2.6234\\
qwen38-flash-next & coco\_captions & T & 1e-30 & 4.624 & 16.103 & 55.517\\
glm53-flash & vqav2 & V & native & 9.6453 & 0.52924 & 8.8705\\
glm53-flash & vqav2 & V & 1e-30 & 10.667 & 4.9454 & 88.498\\
glm53-flash & vqav2 & T & native & 9.8003 & 0.25774 & 4.2855\\
glm53-flash & vqav2 & T & 1e-30 & 10.667 & 4.9454 & 88.5\\
glm53-flash & textvqa & V & native & 2.4048 & 0.14208 & 2.4923\\
glm53-flash & textvqa & V & 1e-30 & 1.4726 & 3.0806 & 50.474\\
glm53-flash & textvqa & T & native & 3.0703 & 0.17173 & 2.6966\\
glm53-flash & textvqa & T & 1e-30 & 1.4727 & 3.0806 & 50.474\\
glm53-flash & chartqa & V & native & 4.7421 & 0.29045 & 4.7186\\
glm53-flash & chartqa & V & 1e-30 & 5.3366 & 2.7918 & 43.81\\
\bottomrule\end{tabular*}
\end{center}

\begin{center}\scriptsize\setlength{\tabcolsep}{2pt}
\begin{tabular*}{\linewidth}{@{\extracolsep{\fill}}lcccccc@{}}\toprule
\multicolumn{7}{l}{\emph{Table~\ref{tab:expanded_endpoints}, continued (4/6)}}\\\midrule
Checkpoint & Case & Dir. & Radius & CE & VJP $L_\infty$ & $L_2$ (FP64)\\\midrule
glm53-flash & chartqa & T & native & 5.1705 & 0.083438 & 1.4467\\
glm53-flash & chartqa & T & 1e-30 & 5.3366 & 2.7918 & 43.81\\
glm53-flash & coco\_captions & V & native & 3.3515 & 0.066736 & 0.96654\\
glm53-flash & coco\_captions & V & 1e-30 & 3.2184 & 0.80718 & 11.6\\
glm53-flash & coco\_captions & T & native & 3.4132 & 0.036132 & 0.53624\\
glm53-flash & coco\_captions & T & 1e-30 & 3.2184 & 0.80718 & 11.6\\
mimo-v25 & vqav2 & V & native & 16.989 & 0.4489 & 7.0703\\
mimo-v25 & vqav2 & V & 1e-30 & 15.127 & 6.1626 & 39.118\\
mimo-v25 & vqav2 & T & native & 16.781 & 1.33 & 5.3946\\
mimo-v25 & vqav2 & T & 1e-30 & 15.127 & 6.1626 & 39.118\\
mimo-v25 & textvqa & V & native & 6.6527 & 0.058257 & 1.1438\\
mimo-v25 & textvqa & V & 1e-30 & 6.6507 & 0.98971 & 5.5658\\
mimo-v25 & textvqa & T & native & 6.6797 & 0.18672 & 0.59433\\
mimo-v25 & textvqa & T & 1e-30 & 6.6507 & 0.98971 & 5.5658\\
mimo-v25 & chartqa & V & native & 4.578 & 0.033004 & 0.48839\\
mimo-v25 & chartqa & V & 1e-30 & 4.491 & 0.20058 & 1.4631\\
mimo-v25 & chartqa & T & native & 4.5292 & 0.1483 & 0.44441\\
mimo-v25 & chartqa & T & 1e-30 & 4.491 & 0.20058 & 1.4631\\
mimo-v25 & coco\_captions & V & native & 3.8478 & 0.037423 & 0.63548\\
mimo-v25 & coco\_captions & V & 1e-30 & 3.8997 & 0.13231 & 0.81725\\
mimo-v25 & coco\_captions & T & native & 3.8273 & 0.069819 & 0.15016\\
mimo-v25 & coco\_captions & T & 1e-30 & 3.8997 & 0.13231 & 0.81725\\
bolt35-74b & vqav2 & V & native & 1.2104 & 0.00077006 & 0.012944\\
bolt35-74b & vqav2 & V & 1e-30 & 1.2404 & 3.4277e+20 & 9.7714e+20\\
bolt35-74b & vqav2 & T & native & 1.2882 & 0.0022786 & 0.016211\\
bolt35-74b & vqav2 & T & 1e-30 & 1.2404 & 3.4277e+20 & 9.7714e+20\\
bolt35-74b & textvqa & V & native & 0.42395 & 0.0013567 & 0.012849\\
bolt35-74b & textvqa & V & 1e-30 & 0.21666 & 1.5534e+20 & 4.4285e+20\\
bolt35-74b & textvqa & T & native & 0.18473 & 0.00097768 & 0.0037801\\
bolt35-74b & textvqa & T & 1e-30 & 0.21666 & 1.5534e+20 & 4.4285e+20\\
\bottomrule\end{tabular*}
\end{center}

\begin{center}\scriptsize\setlength{\tabcolsep}{2pt}
\begin{tabular*}{\linewidth}{@{\extracolsep{\fill}}lcccccc@{}}\toprule
\multicolumn{7}{l}{\emph{Table~\ref{tab:expanded_endpoints}, continued (5/6)}}\\\midrule
Checkpoint & Case & Dir. & Radius & CE & VJP $L_\infty$ & $L_2$ (FP64)\\\midrule
bolt35-74b & chartqa & V & native & 2.4699 & 0.00065946 & 0.006199\\
bolt35-74b & chartqa & V & 1e-30 & 2.4973 & 4.7833e+19 & 1.3592e+20\\
bolt35-74b & chartqa & T & native & 2.5204 & 0.00082859 & 0.0037299\\
bolt35-74b & chartqa & T & 1e-30 & 2.4973 & 4.7833e+19 & 1.3592e+20\\
bolt35-74b & coco\_captions & V & native & 3.0906 & 0.00030446 & 0.0041245\\
bolt35-74b & coco\_captions & V & 1e-30 & 3.1169 & 6.2576e+19 & 1.7838e+20\\
bolt35-74b & coco\_captions & T & native & 3.0741 & 0.00061247 & 0.0045271\\
bolt35-74b & coco\_captions & T & 1e-30 & 3.1169 & 6.2576e+19 & 1.7838e+20\\
lfm3-vl-2b & vqav2 & V & native & 6.3555 & 2.0712 & 25.656\\
lfm3-vl-2b & vqav2 & V & 1e-30 & 0.44274 & 960.69 & 1767.4\\
lfm3-vl-2b & vqav2 & T & native & 0.46903 & 0.9051 & 7.1939\\
lfm3-vl-2b & vqav2 & T & 1e-30 & 0.44274 & 960.69 & 1767.4\\
lfm3-vl-2b & textvqa & V & native & 2.4755 & 0.45975 & 4.4883\\
lfm3-vl-2b & textvqa & V & 1e-30 & 2.3222 & 1020.4 & 2505.3\\
lfm3-vl-2b & textvqa & T & native & 2.3813 & 0.55254 & 5.323\\
lfm3-vl-2b & textvqa & T & 1e-30 & 2.3222 & 1020.4 & 2505.3\\
lfm3-vl-2b & chartqa & V & native & 5.4368 & 0.50882 & 5.596\\
lfm3-vl-2b & chartqa & V & 1e-30 & 5.6968 & 150.99 & 703.31\\
lfm3-vl-2b & chartqa & T & native & 6.0224 & 0.54789 & 4.2809\\
lfm3-vl-2b & chartqa & T & 1e-30 & 5.6968 & 150.99 & 703.31\\
lfm3-vl-2b & coco\_captions & V & native & 4.5351 & 0.13234 & 1.4022\\
lfm3-vl-2b & coco\_captions & V & 1e-30 & 4.6186 & 387.97 & 752.03\\
lfm3-vl-2b & coco\_captions & T & native & 4.6535 & 0.28296 & 2.1137\\
lfm3-vl-2b & coco\_captions & T & 1e-30 & 4.6186 & 387.97 & 752.03\\
gemma4-31b & vqav2 & V & native & 18.379 & 0.02099 & 0.1106\\
gemma4-31b & vqav2 & V & 1e-30 & 19.048 & 2.12e+08 & 7.5863e+08\\
gemma4-31b & vqav2 & T & native & 18.031 & 0.24525 & 0.56952\\
gemma4-31b & vqav2 & T & 1e-30 & 19.048 & 2.12e+08 & 7.5863e+08\\
gemma4-31b & textvqa & V & native & 13.956 & 0.012274 & 0.11652\\
gemma4-31b & textvqa & V & 1e-30 & 15.005 & 9.7232e+05 & 1.2618e+06\\
\bottomrule\end{tabular*}
\end{center}

\begin{center}\scriptsize\setlength{\tabcolsep}{2pt}
\begin{tabular*}{\linewidth}{@{\extracolsep{\fill}}lcccccc@{}}\toprule
\multicolumn{7}{l}{\emph{Table~\ref{tab:expanded_endpoints}, continued (6/6)}}\\\midrule
Checkpoint & Case & Dir. & Radius & CE & VJP $L_\infty$ & $L_2$ (FP64)\\\midrule
gemma4-31b & textvqa & T & native & 15.636 & 0.052124 & 0.1077\\
gemma4-31b & textvqa & T & 1e-30 & 15.005 & 9.7232e+05 & 1.2618e+06\\
gemma4-31b & chartqa & V & native & 8.1855 & 0.014959 & 0.20908\\
gemma4-31b & chartqa & V & 1e-30 & 8.3754 & 1.188e+05 & 1.6447e+05\\
gemma4-31b & chartqa & T & native & 8.4866 & 0.042111 & 0.098052\\
gemma4-31b & chartqa & T & 1e-30 & 8.3754 & 1.188e+05 & 1.6447e+05\\
gemma4-31b & coco\_captions & V & native & 4.1431 & 0.00071255 & 0.0096797\\
gemma4-31b & coco\_captions & V & 1e-30 & 4.1086 & 6508.8 & 14525\\
gemma4-31b & coco\_captions & T & native & 4.1678 & 0.0017408 & 0.0041492\\
gemma4-31b & coco\_captions & T & 1e-30 & 4.1086 & 6508.8 & 14525\\
gemma4-12b & vqav2 & V & native & 13.549 & 0.41748 & 0.62435\\
gemma4-12b & vqav2 & V & 1e-30 & 13.582 & 2.6341e+06 & 5.7082e+06\\
gemma4-12b & vqav2 & T & native & 13.422 & 0.075298 & 0.3148\\
gemma4-12b & vqav2 & T & 1e-30 & 13.582 & 2.6341e+06 & 5.7082e+06\\
gemma4-12b & textvqa & V & native & 7.4924 & 0.039879 & 0.35422\\
gemma4-12b & textvqa & V & 1e-30 & 7.4079 & 1.067e+06 & 1.3782e+06\\
gemma4-12b & textvqa & T & native & 7.31 & 0.060975 & 0.25688\\
gemma4-12b & textvqa & T & 1e-30 & 7.4079 & 1.067e+06 & 1.3782e+06\\
gemma4-12b & chartqa & V & native & 5.2532 & 0.3637 & 1.4741\\
gemma4-12b & chartqa & V & 1e-30 & 5.4546 & 6.7028e+05 & 1.0848e+06\\
gemma4-12b & chartqa & T & native & 5.3305 & 1.8369 & 7.4259\\
gemma4-12b & chartqa & T & 1e-30 & 5.4546 & 6.7028e+05 & 1.0848e+06\\
gemma4-12b & coco\_captions & V & native & 3.0059 & 0.004174 & 0.032798\\
gemma4-12b & coco\_captions & V & 1e-30 & 3.0034 & 9.3484e+05 & 1.3219e+06\\
gemma4-12b & coco\_captions & T & native & 2.991 & 0.0051663 & 0.026289\\
gemma4-12b & coco\_captions & T & 1e-30 & 3.0034 & 9.3484e+05 & 1.3219e+06\\
\bottomrule\end{tabular*}
\end{center}

\noindent\begin{minipage}{\linewidth}\centering\scriptsize\setlength{\tabcolsep}{2pt}
\recordcaption{All tiny-visual-input recovery locations, zero-based. The complete native/tiny visual/text trajectories remain in the artifact.}\label{tab:expanded_recovery}
\begin{tabular*}{\linewidth}{@{\extracolsep{\fill}}lccccc@{}}\toprule
Checkpoint & Case & Recovery & First attn. & Depth & Last RMS\\\midrule
q38-27b & vqav2 & 3 & 3 & 64 & 7.3321\\
q38-27b & textvqa & 3 & 3 & 64 & 7.3321\\
q38-27b & chartqa & 3 & 3 & 64 & 7.3321\\
q38-27b & coco\_captions & 3 & 3 & 64 & 7.3321\\
q35-4b & vqav2 & 3 & 3 & 32 & 1.1037\\
q35-4b & textvqa & 3 & 3 & 32 & 1.1037\\
q35-4b & chartqa & 3 & 3 & 32 & 1.1037\\
q35-4b & coco\_captions & 3 & 3 & 32 & 1.1037\\
q3vl-2b & vqav2 & 0 & 0 & 28 & 19.922\\
q3vl-2b & textvqa & 0 & 0 & 28 & 20.743\\
q3vl-2b & chartqa & 0 & 0 & 28 & 15.724\\
q3vl-2b & coco\_captions & 0 & 0 & 28 & 18.844\\
q25vl-3b & vqav2 & 0 & 0 & 36 & 7.9745\\
q25vl-3b & textvqa & 0 & 0 & 36 & 7.9745\\
q25vl-3b & chartqa & 0 & 0 & 36 & 7.9745\\
q25vl-3b & coco\_captions & 0 & 0 & 36 & 7.9745\\
qwen38-flash-next & vqav2 & 0 & 3 & 48 & 0.75261\\
qwen38-flash-next & textvqa & 0 & 3 & 48 & 0.75261\\
qwen38-flash-next & chartqa & 0 & 3 & 48 & 0.75261\\
qwen38-flash-next & coco\_captions & 0 & 3 & 48 & 0.75261\\
glm53-flash & vqav2 & 0 & 3 & 45 & 0.97874\\
glm53-flash & textvqa & 0 & 3 & 45 & 0.97874\\
glm53-flash & chartqa & 0 & 3 & 45 & 0.97874\\
glm53-flash & coco\_captions & 0 & 3 & 45 & 0.97874\\
mimo-v25 & vqav2 & 0 & 0 & 48 & 4.7344\\
mimo-v25 & textvqa & 0 & 0 & 48 & 4.7344\\
mimo-v25 & chartqa & 0 & 0 & 48 & 4.7344\\
mimo-v25 & coco\_captions & 0 & 0 & 48 & 4.7344\\
bolt35-74b & vqav2 & 7 & 7 & 88 & 19.067\\
bolt35-74b & textvqa & 7 & 7 & 88 & 19.067\\
\bottomrule\end{tabular*}
\end{minipage}\vspace{6pt}

\begin{center}\scriptsize\setlength{\tabcolsep}{2pt}
\begin{tabular*}{\linewidth}{@{\extracolsep{\fill}}lccccc@{}}\toprule
\multicolumn{6}{l}{\emph{Table~\ref{tab:expanded_recovery}, continued (2/2)}}\\\midrule
Checkpoint & Case & Recovery & First attn. & Depth & Last RMS\\\midrule
bolt35-74b & chartqa & 7 & 7 & 88 & 19.067\\
bolt35-74b & coco\_captions & 7 & 7 & 88 & 19.067\\
lfm3-vl-2b & vqav2 & 2 & 2 & 24 & 0.11782\\
lfm3-vl-2b & textvqa & 2 & 2 & 24 & 0.11782\\
lfm3-vl-2b & chartqa & 2 & 2 & 24 & 0.11782\\
lfm3-vl-2b & coco\_captions & 2 & 2 & 24 & 0.11782\\
gemma4-31b & vqav2 & 0 & 0 & 60 & 0.17214\\
gemma4-31b & textvqa & 0 & 0 & 60 & 0.15735\\
gemma4-31b & chartqa & 0 & 0 & 60 & 0.11325\\
gemma4-31b & coco\_captions & 0 & 0 & 60 & 0.11656\\
gemma4-12b & vqav2 & 0 & 0 & 48 & 0.25213\\
gemma4-12b & textvqa & 0 & 0 & 48 & 0.25464\\
gemma4-12b & chartqa & 0 & 0 & 48 & 0.20511\\
gemma4-12b & coco\_captions & 0 & 0 & 48 & 0.24377\\
\bottomrule\end{tabular*}
\end{center}

\noindent\begin{minipage}{\linewidth}\centering\scriptsize\setlength{\tabcolsep}{2pt}
\recordcaption{All 96 G1 cells, preserving every signed loss and input-VJP outcome. No optimizer is used.}\label{tab:expanded_factorial}
\begin{tabular*}{\linewidth}{@{\extracolsep{\fill}}lccccc@{}}\toprule
Checkpoint & Case & Arm & CE & VJP $L_\infty$ & $L_2$ (FP64)\\\midrule
q38-27b & vqav2 & O/K & 16.63 & 4.1018e+13 & 7.7962e+14\\
q38-27b & vqav2 & O/C & 16.63 & 4.4181e+10 & 3.1874e+11\\
q38-27b & vqav2 & R/K & 14.417 & 34.747 & 384.63\\
q38-27b & vqav2 & R/C & 14.417 & 15.621 & 140.05\\
q38-27b & textvqa & O/K & 6.2274 & 3.7647e+12 & 7.1712e+13\\
q38-27b & textvqa & O/C & 6.2274 & 3.8917e+09 & 2.7819e+10\\
q38-27b & textvqa & R/K & 6.1258 & 1.835 & 31.744\\
q38-27b & textvqa & R/C & 6.1258 & 0.78303 & 13.332\\
q38-27b & chartqa & O/K & 5.4426 & 1.5138e+12 & 2.8706e+13\\
q38-27b & chartqa & O/C & 5.4426 & 1.5408e+09 & 1.1281e+10\\
q38-27b & chartqa & R/K & 5.3043 & 1.4304 & 23.791\\
q38-27b & chartqa & R/C & 5.3043 & 1.0307 & 16.358\\
q38-27b & coco\_captions & O/K & 4.0921 & 1.6257e+11 & 3.0424e+12\\
q38-27b & coco\_captions & O/C & 4.0921 & 1.9339e+08 & 1.5053e+09\\
q38-27b & coco\_captions & R/K & 4.0628 & 0.96729 & 12.737\\
q38-27b & coco\_captions & R/C & 4.0628 & 0.58048 & 10.134\\
q35-4b & vqav2 & O/K & 15.359 & 3.9534e+11 & 1.3014e+12\\
q35-4b & vqav2 & O/C & 15.359 & 4.79e+08 & 1.7067e+09\\
q35-4b & vqav2 & R/K & 14.765 & 194.68 & 1036.6\\
q35-4b & vqav2 & R/C & 14.765 & 85.591 & 664.31\\
q35-4b & textvqa & O/K & 2.3692 & 3.5791e+11 & 1.1788e+12\\
q35-4b & textvqa & O/C & 2.3692 & 5.8219e+08 & 1.7506e+09\\
q35-4b & textvqa & R/K & 2.6032 & 59.32 & 330.73\\
q35-4b & textvqa & R/C & 2.6032 & 39.374 & 268.28\\
q35-4b & chartqa & O/K & 3.5866 & 9.2588e+10 & 3.0509e+11\\
q35-4b & chartqa & O/C & 3.5866 & 1.1833e+08 & 3.8871e+08\\
q35-4b & chartqa & R/K & 3.4194 & 16.258 & 127.55\\
q35-4b & chartqa & R/C & 3.4194 & 18.581 & 89.541\\
q35-4b & coco\_captions & O/K & 4.8735 & 6.1058e+10 & 2.0101e+11\\
q35-4b & coco\_captions & O/C & 4.8735 & 9.9007e+07 & 3.0829e+08\\
\bottomrule\end{tabular*}
\end{minipage}\vspace{6pt}

\begin{center}\scriptsize\setlength{\tabcolsep}{2pt}
\begin{tabular*}{\linewidth}{@{\extracolsep{\fill}}lccccc@{}}\toprule
\multicolumn{6}{l}{\emph{Table~\ref{tab:expanded_factorial}, continued (2/3)}}\\\midrule
Checkpoint & Case & Arm & CE & VJP $L_\infty$ & $L_2$ (FP64)\\\midrule
q35-4b & coco\_captions & R/K & 4.8252 & 10.644 & 60.818\\
q35-4b & coco\_captions & R/C & 4.8252 & 6.0225 & 35.258\\
qwen38-flash-next & vqav2 & O/K & 11.496 & 436.05 & 1450.7\\
qwen38-flash-next & vqav2 & O/C & 11.496 & 221.89 & 633.51\\
qwen38-flash-next & vqav2 & R/K & 14.531 & 203.07 & 699.91\\
qwen38-flash-next & vqav2 & R/C & 14.531 & 212.29 & 624.56\\
qwen38-flash-next & textvqa & O/K & 3.7424 & 57.31 & 198.05\\
qwen38-flash-next & textvqa & O/C & 3.7424 & 42.111 & 130.14\\
qwen38-flash-next & textvqa & R/K & 4.2322 & 43.888 & 228.08\\
qwen38-flash-next & textvqa & R/C & 4.2322 & 35.061 & 197.22\\
qwen38-flash-next & chartqa & O/K & 4.5871 & 34.187 & 71.377\\
qwen38-flash-next & chartqa & O/C & 4.5871 & 29.411 & 41.63\\
qwen38-flash-next & chartqa & R/K & 4.5574 & 14.625 & 120.1\\
qwen38-flash-next & chartqa & R/C & 4.5574 & 13.663 & 107.87\\
qwen38-flash-next & coco\_captions & O/K & 4.624 & 16.103 & 55.517\\
qwen38-flash-next & coco\_captions & O/C & 4.624 & 6.7629 & 21.532\\
qwen38-flash-next & coco\_captions & R/K & 4.4957 & 19.68 & 64.769\\
qwen38-flash-next & coco\_captions & R/C & 4.4957 & 9.5073 & 55.017\\
bolt35-74b & vqav2 & O/K & 1.2404 & 3.4277e+20 & 9.7714e+20\\
bolt35-74b & vqav2 & O/C & 1.2404 & 8.6921e+15 & 3.5221e+16\\
bolt35-74b & vqav2 & R/K & 1.1258 & 0.56012 & 5.0514\\
bolt35-74b & vqav2 & R/C & 1.1258 & 0.018053 & 0.26196\\
bolt35-74b & textvqa & O/K & 0.21666 & 1.5534e+20 & 4.4285e+20\\
bolt35-74b & textvqa & O/C & 0.21666 & 3.9499e+15 & 1.6047e+16\\
bolt35-74b & textvqa & R/K & 0.56548 & 0.70068 & 4.5873\\
bolt35-74b & textvqa & R/C & 0.56548 & 0.043995 & 0.31003\\
bolt35-74b & chartqa & O/K & 2.4973 & 4.7833e+19 & 1.3592e+20\\
bolt35-74b & chartqa & O/C & 2.4973 & 1.2058e+15 & 4.8654e+15\\
bolt35-74b & chartqa & R/K & 2.4529 & 0.23809 & 1.9651\\
bolt35-74b & chartqa & R/C & 2.4529 & 0.020196 & 0.13696\\
\bottomrule\end{tabular*}
\end{center}

\begin{center}\scriptsize\setlength{\tabcolsep}{2pt}
\begin{tabular*}{\linewidth}{@{\extracolsep{\fill}}lccccc@{}}\toprule
\multicolumn{6}{l}{\emph{Table~\ref{tab:expanded_factorial}, continued (3/3)}}\\\midrule
Checkpoint & Case & Arm & CE & VJP $L_\infty$ & $L_2$ (FP64)\\\midrule
bolt35-74b & coco\_captions & O/K & 3.1169 & 6.2576e+19 & 1.7838e+20\\
bolt35-74b & coco\_captions & O/C & 3.1169 & 1.5881e+15 & 6.4252e+15\\
bolt35-74b & coco\_captions & R/K & 3.1079 & 0.23106 & 2.4361\\
bolt35-74b & coco\_captions & R/C & 3.1079 & 0.014407 & 0.13283\\
lfm3-vl-2b & vqav2 & O/K & 0.44274 & 960.69 & 1767.4\\
lfm3-vl-2b & vqav2 & O/C & 0.44274 & 88.42 & 728.79\\
lfm3-vl-2b & vqav2 & R/K & 0.17309 & 23.466 & 42.762\\
lfm3-vl-2b & vqav2 & R/C & 0.17309 & 1.7868 & 16.651\\
lfm3-vl-2b & textvqa & O/K & 2.3222 & 1020.4 & 2505.3\\
lfm3-vl-2b & textvqa & O/C & 2.3222 & 111.43 & 667.26\\
lfm3-vl-2b & textvqa & R/K & 2.3789 & 10.72 & 47.453\\
lfm3-vl-2b & textvqa & R/C & 2.3789 & 3.4002 & 23.366\\
lfm3-vl-2b & chartqa & O/K & 5.6968 & 150.99 & 703.31\\
lfm3-vl-2b & chartqa & O/C & 5.6968 & 39.138 & 249.79\\
lfm3-vl-2b & chartqa & R/K & 5.5194 & 9.7559 & 50.756\\
lfm3-vl-2b & chartqa & R/C & 5.5194 & 4.7779 & 23.143\\
lfm3-vl-2b & coco\_captions & O/K & 4.6186 & 387.97 & 752.03\\
lfm3-vl-2b & coco\_captions & O/C & 4.6186 & 27.616 & 173.85\\
lfm3-vl-2b & coco\_captions & R/K & 4.5964 & 17.948 & 33.523\\
lfm3-vl-2b & coco\_captions & R/C & 4.5964 & 1.4867 & 15.463\\
glm53-flash & vqav2 & O/K & 10.667 & 4.9454 & 88.498\\
glm53-flash & vqav2 & O/C & 10.667 & 4.9051 & 87.726\\
glm53-flash & vqav2 & R/K & 10.704 & 7.2547 & 127.46\\
glm53-flash & vqav2 & R/C & 10.704 & 7.2432 & 126.02\\
glm53-flash & textvqa & O/K & 1.4726 & 3.0806 & 50.474\\
glm53-flash & textvqa & O/C & 1.4726 & 3.0641 & 50.412\\
glm53-flash & textvqa & R/K & 1.8111 & 3.5934 & 57.561\\
glm53-flash & textvqa & R/C & 1.8111 & 3.5255 & 57.641\\
glm53-flash & chartqa & O/K & 5.3366 & 2.7918 & 43.81\\
glm53-flash & chartqa & O/C & 5.3366 & 2.7977 & 42.443\\
glm53-flash & chartqa & R/K & 5.4803 & 2.4184 & 42.046\\
glm53-flash & chartqa & R/C & 5.4803 & 2.3727 & 41.077\\
glm53-flash & coco\_captions & O/K & 3.2184 & 0.80718 & 11.6\\
glm53-flash & coco\_captions & O/C & 3.2184 & 0.69883 & 11.487\\
glm53-flash & coco\_captions & R/K & 3.1354 & 0.72886 & 12.048\\
glm53-flash & coco\_captions & R/C & 3.1354 & 0.66443 & 11.972\\
\bottomrule\end{tabular*}
\end{center}

\noindent\begin{minipage}{\linewidth}\centering\scriptsize\setlength{\tabcolsep}{2pt}
\recordcaption{All-role natural interface census of the eleven complete checkpoints.}\label{tab:expanded_natural}
\begin{tabular*}{\linewidth}{@{\extracolsep{\fill}}lccccc@{}}\toprule
Checkpoint & Role & Tokens & $q\le1$ & Exact zero & Minimum q\\\midrule
q38-27b & visual & 30033 & 0 & 0 & 193.92\\
q38-27b & text & 2548 & 0 & 0 & 10.22\\
q38-27b & markers & 384 & 0 & 0 & 11.721\\
q35-4b & visual & 30033 & 0 & 0 & 22.289\\
q35-4b & text & 2548 & 0 & 0 & 9.6793\\
q35-4b & markers & 384 & 0 & 0 & 9.4048\\
q3vl-2b & visual & 30033 & 0 & 0 & 178.83\\
q3vl-2b & text & 1780 & 0 & 0 & 24.148\\
q3vl-2b & markers & 640 & 0 & 0 & 12.68\\
q25vl-3b & visual & 30501 & 0 & 0 & 236.48\\
q25vl-3b & text & 2932 & 0 & 0 & 13.326\\
q25vl-3b & markers & 896 & 0 & 0 & 13.834\\
qwen38-flash-next & visual & 30033 & 0 & 0 & 9.0077\\
qwen38-flash-next & text & 2036 & 0 & 0 & 1.5072\\
qwen38-flash-next & markers & 896 & 0 & 0 & 5.5398\\
glm53-flash & visual & 31397 & 0 & 0 & 1.4052\\
glm53-flash & text & 1871 & 242 & 0 & 0.68033\\
glm53-flash & markers & 1024 & 512 & 0 & 0.59514\\
mimo-v25 & visual & 30033 & 0 & 0 & 5.1127\\
mimo-v25 & text & 3572 & 0 & 0 & 1.9305\\
mimo-v25 & markers & 1152 & 0 & 0 & 1.9911\\
bolt35-74b & visual & 30856 & 0 & 0 & 28.574\\
bolt35-74b & text & 2332 & 0 & 0 & 2.7839\\
bolt35-74b & markers & 1152 & 0 & 0 & 4.2822\\
lfm3-vl-2b & visual & 30033 & 0 & 0 & 3.7098\\
lfm3-vl-2b & text & 1755 & 0 & 0 & 3.2062\\
lfm3-vl-2b & markers & 1024 & 0 & 0 & 2.7416\\
gemma4-31b & visual & 16263 & 0 & 0 & 1127.5\\
gemma4-31b & text & 2043 & 0 & 0 & 870.07\\
gemma4-31b & markers & 1024 & 0 & 0 & 929.32\\
gemma4-12b & visual & 16263 & 0 & 0 & 1935.4\\
gemma4-12b & text & 2043 & 0 & 0 & 930.21\\
gemma4-12b & markers & 1024 & 0 & 0 & 965.79\\
\bottomrule\end{tabular*}
\end{minipage}\vspace{6pt}

\end{document}